\documentclass{article}

\usepackage{microtype}
\usepackage{graphicx}
\usepackage{subcaption}
\usepackage{booktabs} % for professional tables

\usepackage{hyperref}

\usepackage[accepted]{icml2026}

\usepackage{amsmath}
\usepackage{amssymb}
\usepackage{mathtools}
\usepackage{amsthm}

\usepackage[capitalize,noabbrev]{cleveref}

\theoremstyle{plain}

\theoremstyle{definition}

\theoremstyle{remark}

\usepackage[textsize=tiny]{todonotes}
\usepackage{hyperref}
\usepackage{url}
\usepackage{amsmath}
\usepackage{amssymb}
\usepackage{mathtools}
\usepackage{amsthm}

\usepackage{multirow}
\usepackage[table]{xcolor}
\usepackage{makecell}
\usepackage{graphicx}
\usepackage{cuted}
\usepackage{caption}
\usepackage{subcaption}
\usepackage{xcolor}
\colorlet{headercolor}{gray!20}

\usepackage{microtype}
\usepackage{nicefrac}
\usepackage[american]{babel}
\usepackage{multicol}

\usepackage{xspace} 
\usepackage{tabularx}
\usepackage{enumitem}

\usepackage{fontawesome5}
\usepackage{hyperref}

\usepackage{booktabs} % for professional tables
\usepackage{wrapfig} % for wrapfigure environment

\usepackage[table]{xcolor}
\usepackage{booktabs}

\usepackage{caption}

\definecolor{ssaBlue}{HTML}{E6F2FF}
\definecolor{teacherGray}{gray}{0.9}

\ifodd 1
\else
\fi
\icmltitlerunning{Student Decisions Also Matter in On-Policy Distillation}

\begin{document}

\twocolumn[
  \icmltitle{Student Decisions Also Matter in On-Policy Distillation}



  \icmlsetsymbol{equal}{*}

  \begin{icmlauthorlist}
    \icmlauthor{Ziwei Liu}{scu,comp}
    \icmlauthor{Zhiyu Pan}{comp,hust}
    \icmlauthor{Xiliang Zhang}{comp}
    \icmlauthor{Ai Han$\dagger$}{comp}
  \end{icmlauthorlist}

  \icmlaffiliation{scu}{Department of Computer Science and Technology, Sichuan University, Chengdu, China}
  \icmlaffiliation{hust}{School of Artificial Intelligence and Automation, Huazhong University of Science and Technology, Wuhan, China}
  \icmlaffiliation{comp}{JD Retail, Beijing, China}

  \icmlcorrespondingauthor{Ai Han}{hanai5@jd.com}

  \icmlkeywords{Machine Learning, ICML}

  \vskip 0.3in
]



\printAffiliationsAndNotice{}  % no special notice (required even if empty)

\begin{abstract}
On-policy distillation (OPD) has emerged as an effective approach for large language model (LLM) self-improvement. However, we identify a overlooked issue: OPD can degrade the student's existing competence. On cases where the student can solve correctly, teacher lead the students to make errors after OPD, hence degrading capabilities the student possessed before distillation. To address this, we propose \textbf{S}elective \textbf{S}elf-\textbf{A}nchoring (SSA), a simple yet effective method that protects the student's existing capability. SSA identifies trajectories where the student already produces correct answers, then localizes tokens at which the teacher assigns lower probability than the student, which indicates disagreement with the student's choices. At these positions, SSA adaptively generates a resistance proportional to divergence between teacher and student, reducing the teacher's learning pressure where it conflicts with the student's competence. Extensive experiments on math reasoning tasks across various teacher-student size pairs show that compared to baselines, SSA reduces the loss of the student's existing capabilities during distillation while acquiring more new knowledge, and achieves better performance on multiple test benchmarks.
\end{abstract}

\section{Introduction}

On-policy distillation (OPD) has emerged as a post-training paradigm for large language models~\cite{opd1,rethinkingopd,surveyopd}, combining the complementary strengths of reinforcement learning with verifiable rewards (RLVR)~\cite{rlvrdeepseekmath, deepseekr1,dapomath} and traditional knowledge distillation~\cite{kdllm,kdllmsurvey}. Conventional distillation supervises the student on teacher-generated trajectories, which introduces exposure bias since the student encounters prefix distributions that differ from those produced by its own policy. RLVR alleviates this by optimizing on the student's own rollouts, but its outcome-level rewards are sparse and provide insufficient guidance for intermediate reasoning steps. OPD resolves both limitations: it draws trajectories from the student's current policy while supplying dense, token-level supervision from a teacher, enabling fine-grained credit assignment without distribution mismatch. As OPD drives the student's policy toward the teacher's distribution at every token position, we propose a assumption: does this alignment will erode the student's own correct behaviors?

\begin{figure}[t!]
    \centering
    \begin{subfigure}[b]{\columnwidth}
        \centering
        \includegraphics[width=0.99\columnwidth]{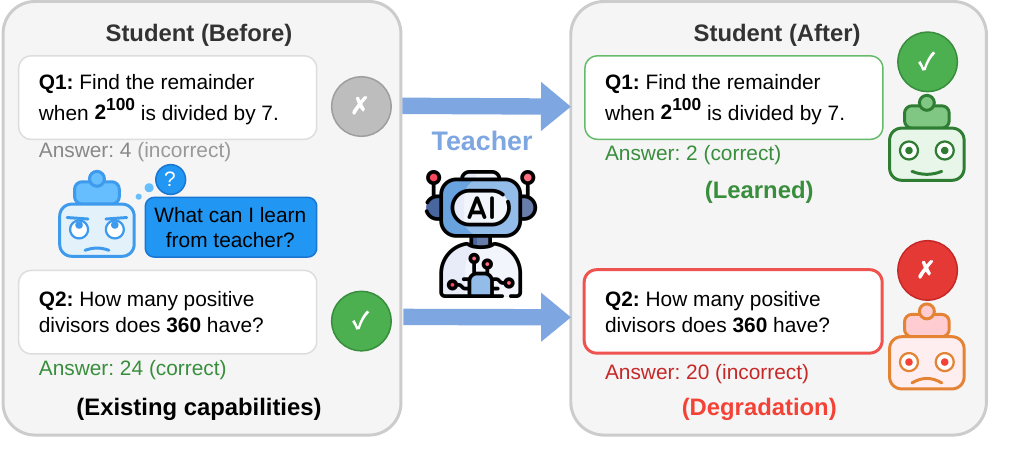}
        \caption{Conceptual illustration of student capability degradation.}
        \label{fig:motivation}
    \end{subfigure}
    
    \vspace{1ex}
    
    \begin{subfigure}[b]{0.48\columnwidth}
        \centering
        \includegraphics[width=\columnwidth]{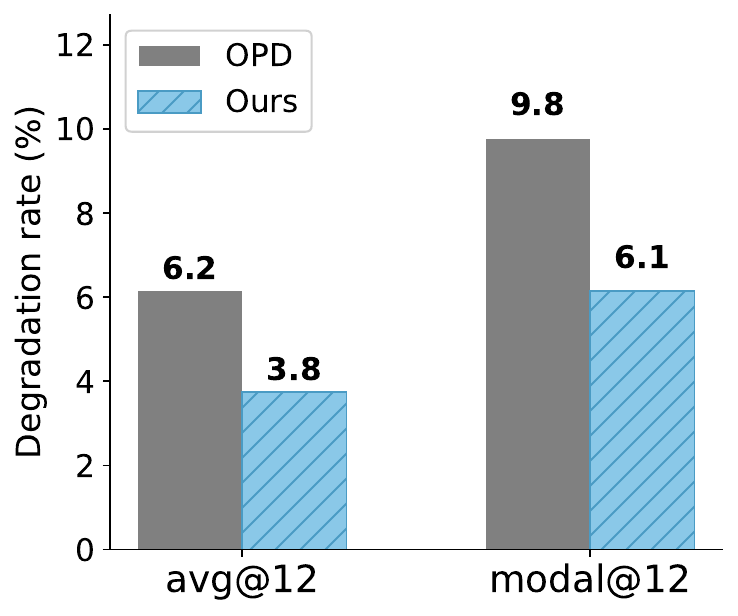}
        \caption{Across metrics.}
        \label{fig:forgetting_metric}
    \end{subfigure}
    \hfill
    \begin{subfigure}[b]{0.48\columnwidth}
        \centering
        \includegraphics[width=\columnwidth]{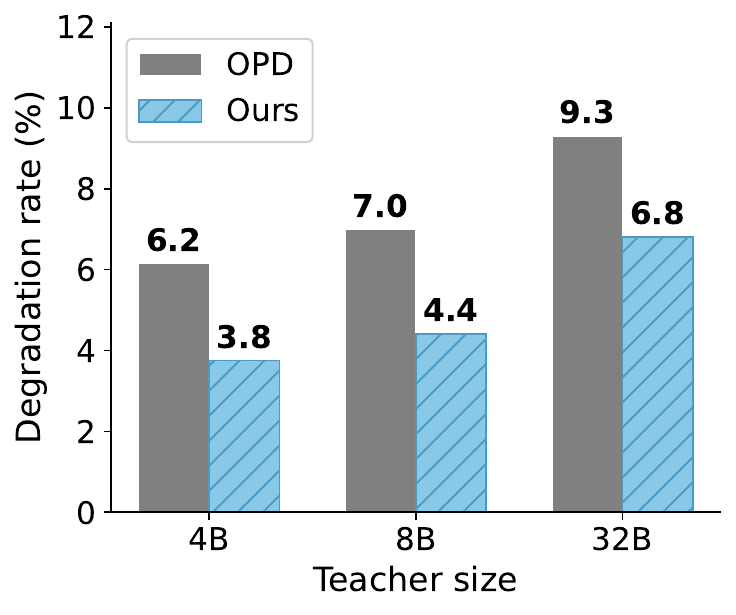}
        \caption{Across teacher sizes.}
        \label{fig:forgetting_size}
    \end{subfigure}
    \caption{Student capability degradation ($\downarrow$) in OPD. (a) Conceptual illustration: problems the student can solve before distillation become unsolvable afterward. (b) With a 4B-RL teacher, OPD degrades the student's existing correct behaviors across metrics. (c) The degradation sustains as teacher size scales with avg@12.}
    \label{fig:forgetting}
    \vspace{-2ex}
\end{figure}

Prior works advance OPD yet primarily focus on the direction and efficiency of the distillation signal. Some studies refine the distillation objective by introducing reward extrapolation or reference models to help the student extract more from the teacher~\cite{exopd,opcd,uniopd,weak2strong,revisitingopd}. Others improve distillation efficiency by restricting supervision to response prefixes~\cite{fastopd,lightningopd,pruneopd}. 

Recent works also leverage verifiable outcomes to make distillation more selective, such as enforcing reward-sign alignment via ReLU gating~\cite{opdvr}, weighting forward-KL teacher actions by counterfactual student advantages~\cite{teacherfollow}, or masking conflicting turn-level supervision in multi-turn agents~\cite{beyondteacher}. However, these methods either rely on hard clipping that discards useful teacher signals, or depend on multi-rollout forward-KL estimation and discrete agent turns. Preserving a student's own strengths in single-rollout reasoning without blocking beneficial teacher guidance remains underexplored. On trajectories that student solves correctly, OPD continues to push the student aligning with teacher's distribution, regardless of whether the student's original choice is appropriate. When the teacher assigns lower probability to such a choice than the student, distillation suppresses a correct behavior and may erode the student's existing strengths rather than improving them, as illustrated in Figure~\ref{fig:motivation}.

To motivate this, we conduct a math reasoning study on DAPO-Math-17K~\cite{dapomath}. We train a Qwen3-1.7B student under OPD with three reinforcement learning enhanced teacher sizes (4B-RL, 8B-RL, 32B-RL)~\cite{qwen3} and measure degradation in Figure~\ref{fig:forgetting_metric} and~\ref{fig:forgetting_size}: the fraction of questions the student solves before distillation but fails to solve afterward. We find that the student's existing capabilities degrade after distillation, and this degradation persists as the teacher scales up, indicating that increasing teacher capacity does not alleviate the erosion. These findings suggest that aligning the student toward the teacher's distribution at every token position is undesirable. On correct trajectories, some tokens reflect appropriate choices from the student's own policy, and shifting them toward the teacher yields no benefit while risking erosion. A natural idea is to regularize the student toward its initial policy via KL divergence~\cite{ewc}. However, KL pushes the student back toward its initial distribution, which would also revert what the student has already learned from the teacher. Rather than pulling backward, we need to attenuate the teacher's pressure on trajectory the student handles correctly, so that existing capabilities are preserved without impeding further learning.

To address this, we propose SSA, a simple yet effective method that protects the student's existing capabilities during OPD by selectively reinforcing tokens at risk of erosion. We revisit OPD from a credit assignment perspective: on trajectories the student solves correctly, the distillation reward can be decomposed into a beneficial signal where the teacher guides the student toward better choices, and a threatening signal where the teacher suppresses choices the student handles well. SSA resolves this by contrasting the teacher's assessment against the student's current policy to localize threatening tokens, then attenuating the teacher's pressure at these positions. We design SSA with two levels of selectivity: (i) \textbf{trajectory-level}, activating only on responses the student already solves correctly, where its current choices carry reliable capability signal; and (ii) \textbf{token-level}, where it identifies at-risk tokens as those on which the teacher assigns lower probability than the student, and attenuates the teacher's learning pressure at these tokens with an adaptive strength. The strength scales with the degree of conflict and saturates before reversing the distillation direction. We evaluate SSA on seven math reasoning benchmarks. The main contributions are as follows:

\vspace{-0.5em}

\begin{itemize}
    \item We identify a issue in on-policy distillation: the teacher's guidance can suppress student's existing positive capability, and lead to deterioration of previous correct behaviors after distillation.

    \item We propose Selective Self-Anchoring (SSA), a method identifies trajectories where the student produces correct outcomes, then detects token-level teacher--student conflicts within these trajectories, and applies adaptive anchoring resistance proportional to the conflict magnitude, reducing the teacher's distillation intensity to prevent students from degradation.

    \item Extensive experiments on math reasoning demonstrate that SSA mitigates student's capability degradation while still benefiting from teacher's guidance, and outperforms baselines across multiple benchmarks.
\end{itemize}

\section{Preliminary: On-Policy Distillation}
\label{sec:prelim}

Let $\pi_{S}$ (parameterized by $\theta$) and $\pi_{T}$ denote the student and fixed teacher policies, respectively. Given a prompt $x \sim \mathcal{D}$, the student generates $y = (y_{1}, \dots, y_{|y|}) \sim \pi_{S}(\cdot \mid x)$, with context $c_{t} = (x, y_{<t})$ at step $t$. Writing $\bar{\pi}_{S} = \mathrm{sg}(\pi_{S})$ for the stop-gradient sampling policy, OPD minimizes the token-level reverse KL divergence on student rollouts:
\begin{equation}
\mathcal{L}_{\mathrm{OPD}}
= \mathbb{E}_{y \sim \bar{\pi}_{S}} \!\left[ \sum_{t=1}^{|y|} \mathrm{KL}\big(\pi_{S}(\cdot \mid c_{t}) \,\|\, \pi_{T}(\cdot \mid c_{t})\big) \right].
\label{eq:opd}
\end{equation}
By the score-function identity, its negative gradient yields an unbiased policy-gradient update:
\begin{equation}
-\nabla_{\theta}\mathcal{L}_{\mathrm{OPD}}
= \mathbb{E}_{y \sim \pi_{S}} \!\left[ \sum_{t=1}^{|y|} r_{t}\,\nabla_{\theta}\log \pi_{S}(y_{t} \mid c_{t}) \right],
\label{eq:opd_pg}
\end{equation}
where $r_{t} = \log\frac{\pi_{T}(y_{t}\mid c_{t})}{\pi_{S}(y_{t}\mid c_{t})}$ is the implicit token-level reward, reinforcing teacher-favored tokens ($r_{t} > 0$) while suppressing disfavored ones ($r_{t} < 0$).

\section{Method}

\begin{figure*}[t]
    \centering
    \includegraphics[width=\textwidth]{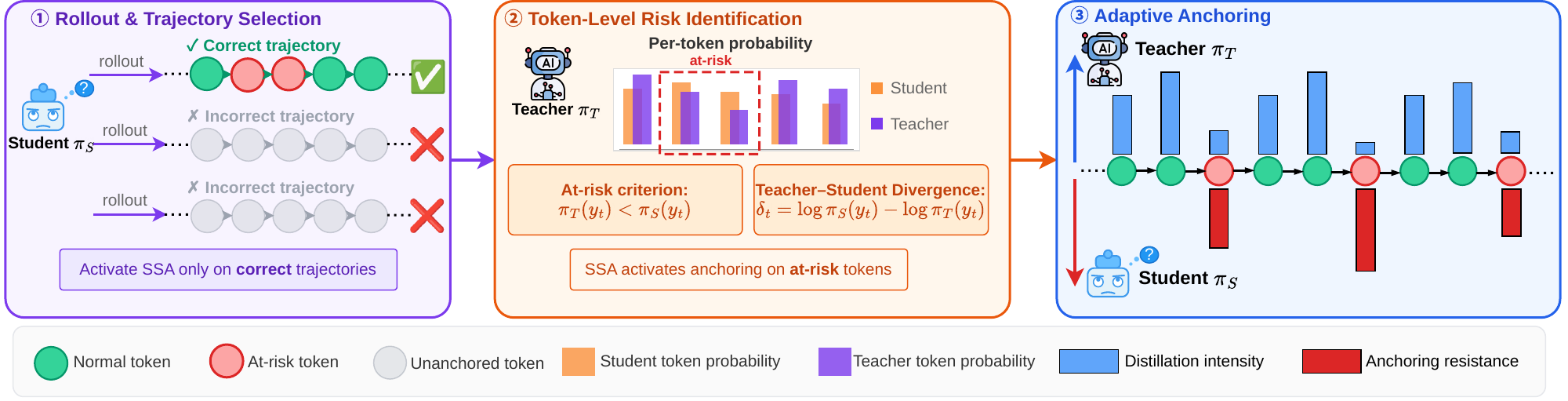}
    \caption{Overview of Selective Self-Anchoring (SSA). (1) The student generates rollouts and SSA activates only on trajectories with verified correct outcomes, preserving standard OPD on incorrect ones. (2) Within each correct trajectory, at-risk tokens are detected where the student assigns higher probability than the teacher, indicating teacher-student conflicts that risk eroding the student's existing competence. (3) Conflict severity is quantified by the log-probability divergence and adaptive anchoring attenuates the teacher's negative distillation pressure at these tokens without reversing the learning direction.}
    \label{fig:method}
    \vspace{-2ex}
\end{figure*}

\subsection{Overview}
\label{sec:methodoverview}

Protecting the student's existing capabilities during OPD presents two challenges: i) the teacher cannot judge where its own supervision is threatening, so the reference must come from the student; and ii) protection should not block learning entirely, but rather adaptively scale the student's uptake of beneficial signals, since reversing the learning direction corrupts capabilities the student has already acquired.

To address both, SSA adopts a selective perspective, as illustrated in Figure~\ref{fig:method}. It contrasts the teacher's token-level supervision against the student's current policy to localize tokens where the teacher suppresses choices the student already handles well. At precisely these positions, SSA attenuates the teacher's distillation pressure with an adaptive strength that grows with the degree of conflict and is bounded so that the learning signal is reduced but never flipped in direction.

\subsection{Trajectory-Level Activation}
\label{sec:method:trajectory}

Although the reverse-KL objective in Eq.~\eqref{eq:opd} grounds learning in the student's own rollouts, its \emph{zero-forcing} property becomes harmful on trajectories where the student already produces a correct final answer. Specifically, in Eq.~\eqref{eq:opd_pg}, the implicit reward $r_t = \log\frac{\pi_T(y_t \mid c_t)}{\pi_S(y_t \mid c_t)}$ becomes negative---and unboundedly so as $\pi_T(y_t \mid c_t) \to 0$---whenever $\pi_T(y_t \mid c_t) < \pi_S(y_t \mid c_t)$, meaning the teacher suppresses a token the student has chosen well.

On a correct trajectory, every token contributes to a successful outcome, and blindly suppressing
such tokens risks eroding the student's existing competence. To address this, SSA introduces
a trajectory-level gating criterion. Let $R \in \{0, 1\}$ denote the verifiable reward for
response $y$, where $R = 1$ indicates a correct final answer. We define the trajectory-level gating function:
\begin{equation}
    g(y) = \begin{cases}
        1, & \text{if } R > 0, \\[4pt]
        0, & \text{otherwise}.
    \end{cases}
    \label{eq:traj_mask}
\end{equation}
When $g(y) = 0$, the trajectory is incorrect and the standard OPD objective (Eq.~\eqref{eq:opd}) is applied without
modification. When $g(y) = 1$, SSA further examines each token for conflict between teacher and student, and then applies adaptive anchoring to reduce distillation intensity at those positions.

\subsection{Token-Level Conflict Detection}
\label{sec:method:conflict}

On trajectories where $g(y) = 1$, SSA examines each token for potential conflicts between teacher and student. We define the teacher--student conflict at token $y_t$ as:
\begin{equation}
    \delta_t = \log \pi_S(y_t \mid c_t) - \log \pi_T(y_t \mid c_t),
    \label{eq:conflict}
\end{equation}
where a positive $\delta_t$ indicates that student assigns higher log-probability to the sampled token than the teacher, which means the student endorses current token choice more strongly than teacher. We identify token $y_t$ as \emph{at-risk} when:
\begin{equation}
    \delta_t > 0 \;\Longleftrightarrow\; \pi_T(y_t \mid c_t) < \pi_S(y_t \mid c_t),
    \label{eq:at_risk}
\end{equation}
meaning the teacher actively suppresses a token the student has chosen. The magnitude
$\delta_t$ quantifies the severity of the conflict: a larger $\delta_t$ implies the student
is substantially more confident than the teacher, and thus the teacher's guidance at this
position poses a greater threat to the student's existing competence. We collect all at-risk tokens within a correct trajectory into the conflict set:
\begin{equation}
    \mathcal{C}(y) = \big\{\, t \;\big|\; g(y) = 1 \;\wedge\; \delta_t > 0 \,\big\},
    \label{eq:conflict_set}
\end{equation}
which defines the scope where adaptive anchoring will be applied in the subsequent step.

\subsection{Adaptive Anchoring}
\label{sec:method:anchoring}

On the at-risk tokens in $\mathcal{C}(y)$, the implicit reward $r_t = -\delta_t$ is negative, meaning the teacher's gradient suppresses a token that student accepts. SSA conducts an adaptive anchor that partially offsets the negative reward in proportion to conflict magnitude $\delta_t$. We define the adaptive anchoring coefficient:
\begin{equation}
    \beta_t = \frac{\delta_t}{\delta_t + \tau},
    \label{eq:beta}
\end{equation}
where $\tau > 0$ is a temperature parameter controlling the sensitivity of the
anchoring response. By construction, $\beta_t \in (0, 1)$ for all at-risk tokens: it approaches zero when the conflict is negligible, leaving the distillation nearly unchanged, and increases as $\delta_t$ grows to
provide stronger resistance against the teacher's threatening guidance. The anchored token-level reward is:
\begin{equation}
    \tilde{r}_t = r_t + \mathbf{1}\!\left[t \in \mathcal{C}(y)\right] \cdot \beta_t \, \delta_t,
    \label{eq:anchored_reward}
\end{equation}
where the indicator restricts anchoring to at-risk tokens within correct trajectories. For tokens not in $\mathcal{C}(y)$, $\tilde{r}_t = r_t$ and distillation proceeds unchanged. On at-risk tokens, adding the anchor term $\beta_t \delta_t$ to $r_t = -\delta_t$ yields $\tilde{r}_t = -(1-\beta_t)\,\delta_t = -\frac{\tau\,\delta_t}{\delta_t + \tau}$. This replaces the unbounded reverse-KL penalty $-\delta_t$ with a smooth, bounded saturation curve whose magnitude never exceeds $\tau$: minor conflicts ($\delta_t \ll \tau$) retain most of the original teacher signal, whereas severe conflicts ($\delta_t \gg \tau$) receive strong resistance without reversing the distillation direction. Overall, the pseudo-code of SSA is summarized in Algorithm~\ref{alg:ssa}, and the resulting policy-gradient update replaces $r_t$ with $\mathrm{sg}(\tilde{r}_t)$ in Eq.~\eqref{eq:opd_pg}:
\begin{equation}
    -\nabla_\theta \mathcal{L}_{\mathrm{SSA}}
    = \mathbb{E}_{x,\, y \sim \pi_S}
    \left[ \sum_{t=1}^{|y|} \mathrm{sg}(\tilde{r}_t) \,
     \nabla_\theta \log \pi_S(y_t \mid c_t) \right].
    \label{eq:ssa_grad}
\end{equation}

\begin{algorithm}[t]
\caption{Selective Self-Anchoring (SSA)}
\label{alg:ssa}
\begin{algorithmic}[1]
\REQUIRE Student $\pi_S$, teacher $\pi_T$, temperature $\tau$, learning rate $\eta$, prompt distribution $\mathcal{D}$
\WHILE{not converged}
    \STATE Sample $x \sim \mathcal{D}$, $y \sim \pi_S(\cdot \mid x)$; compute reward $R$
    \FOR{$t = 1$ \textbf{to} $|y|$}
        \STATE $\delta_t \gets \log \pi_S(y_t \mid c_t) - \log \pi_T(y_t \mid c_t)$
        \STATE \textbf{if} $R > 0$ \textbf{and} $\delta_t > 0$ \textbf{then}
            $\beta_t \gets \frac{\delta_t}{\delta_t + \tau}$;\ \ $\tilde{r}_t \gets -(1-\beta_t)\,\delta_t$
        \STATE \textbf{else} $\tilde{r}_t \gets -\delta_t$
    \ENDFOR
    \STATE $\theta \gets \theta + \eta \sum_{t=1}^{|y|} \mathrm{sg}(\tilde{r}_t)\,\nabla_\theta \log \pi_S(y_t \mid c_t)$
\ENDWHILE
\end{algorithmic}
\end{algorithm}

\section{Experiments}

\subsection{Experimental Setups}

\noindent\textbf{Benchmarks.} 
We evaluate the math reasoning ability of all setting on the following benchmarks: AIME 2024~\cite{aime24}, AIME 2025~\cite{aime25}, AIME 2026~\cite{hmmt25}, HMMT 2025~\cite{hmmt25}, MATH-500, AMC 2023 and OlympiadBench~\cite{olympiadbench}. For OlympiadBench, we exclude the proof problems. For training datasets, we leverage DAPO-Math-17K~\cite{dapomath} and DeepMath~\cite{deepmath}. DAPO-Math-17K comprises 17000 math problems with verifiable final answers collected from diverse olympiads and contests. DeepMath consists of challenging mathematics problems stratified by difficulty, from which we use the highest-difficulty
Level-6 split.

% \noindent\textbf{Baselines and Evaluation Metrics.}
% We compare our method against four on-policy distillation baselines: OPD~\cite{rethinkingopd}, ExOPD~\cite{exopd}, Uni-OPD~\cite{uniopd}, and OPDVR~\cite{opdvr}. For evaluation, we sample $n=12$ responses per problem at temperature $1.0$ with $\text{top-}p=1.0$. We report two metrics: \emph{avg@12}, the average per-sample accuracy; and \emph{modal@12}, the accuracy of the most frequent answer per problem. To quantify capability changes, let $s_i^{(0)}, s_i \in [0, 1]$ denote the score of problem $i$ before and after distillation. Given the initially solved subset $\mathcal{S}_+ = \{i \mid s_i^{(0)} > 0\}$ and unsolved subset $\mathcal{S}_- = \{i \mid s_i^{(0)} = 0\}$, we define the degradation rate and acquisition rate as:
% \begin{equation}
% \begin{aligned}
%     \mathrm{Deg} &= \frac{1}{|\mathcal{S}_+|}\!\sum_{i \in \mathcal{S}_+}\!\max\!\big(0,\, s_i^{(0)} - s_i\big), \\
%     \mathrm{Acq} &= \frac{1}{|\mathcal{S}_-|}\!\sum_{i \in \mathcal{S}_-}\!\max\!\big(0,\, s_i - s_i^{(0)}\big).
% \end{aligned}
% \label{eq:deg_acq}
% \end{equation}

\begin{table*}[t]
\centering
\small
\caption{Setting 1: Student fixed as \textbf{Qwen3-1.7B}, scaling the teacher from 4B to 32B. Each cell reports \textbf{avg@12 / modal@12}. \textbf{Bold} indicates the best result per column within each teacher block.}
\label{tab:main_s1}
\begin{tabular}{l|l|cccccccc}
\toprule
\textbf{Method} & \textbf{Teacher} & \textbf{AIME24} & \textbf{AIME25} & \textbf{AIME26} & \textbf{AMC23} & \textbf{HMMT25} & \textbf{MATH500} & \textbf{Olympiad} & \textbf{Avg.} \\
\midrule

Student & \multicolumn{1}{c|}{---} & 10.2/20.0 & 5.4/13.3 & 4.9/13.3 & 38.2/47.5 & 4.4/6.7 & 68.0/76.8 & 36.1/52.4 & 23.9/32.9 \\
\midrule
\rowcolor{teacherGray}
Teacher & \multirow{5}{*}{4B-RL} & 27.8/43.3 & 21.7/30.0 & 18.9/30.0 & 68.8/82.5 & 11.4/16.7 & 85.0/91.6 & 60.1/68.8 & 41.9/51.8 \\
OPD &  & 10.6/30.0 & 7.5/16.7 & 9.7/\textbf{16.7} & 44.2/\textbf{65.0} & 4.7/10.0 & 72.0/\textbf{84.8} & 44.4/59.3 & 27.6/40.4 \\
ExOPD &  & 15.2/26.7 & 12.3/20.0 & 11.7/\textbf{16.7} & \textbf{52.1}/\textbf{65.0} & \textbf{9.2}/\textbf{13.3} & 74.1/84.4 & \textbf{49.3}/59.7 & 32.0/40.8 \\
Uni-OPD &  & 15.6/20.0 & 10.8/13.3 & 10.8/\textbf{16.7} & 49.4/57.5 & 6.9/10.0 & 74.8/80.6 & 47.8/54.6 & 30.9/36.1 \\
OPDVR &  & 14.7/20.0 & 12.2/\textbf{20.0} & 11.1/13.3 & 49.2/62.5 & 8.1/10.0 & \textbf{76.2}/84.6 & 47.9/58.0 & 31.3/38.3 \\
\rowcolor{ssaBlue}
SSA (ours) &  & \textbf{19.7}/\textbf{40.0} & \textbf{16.4}/\textbf{20.0} & \textbf{14.4}/\textbf{16.7} & 49.6/60.0 & 7.2/10.0 & 75.8/83.4 & 48.9/\textbf{61.1} & \textbf{33.1}/\textbf{41.6} \\
\midrule
\rowcolor{teacherGray}
Teacher & \multirow{5}{*}{8B-RL} & 31.1/50.0 & 22.2/30.0 & 19.7/23.3 & 68.5/85.0 & 10.0/16.7 & 85.4/92.0 & 62.2/70.1 & 42.7/52.4 \\
OPD &  & 11.7/16.7 & 9.2/13.3 & 7.5/10.0 & 44.6/55.0 & 4.2/6.7 & 72.0/80.8 & 43.0/52.5 & 27.5/33.6 \\
ExOPD &  & \textbf{18.1}/\textbf{30.0} & 12.1/16.7 & 8.2/13.3 & 50.0/\textbf{62.5} & 6.1/6.7 & 72.0/81.2 & 46.9/58.1 & 30.5/38.4 \\
Uni-OPD &  & 17.5/26.7 & 12.2/16.7 & 9.4/10.0 & \textbf{50.0}/57.5 & 5.0/6.7 & 74.7/80.8 & 47.3/54.5 & 30.9/36.1 \\
OPDVR &  & 15.3/20.0 & 10.3/13.3 & 8.6/\textbf{16.7} & 48.5/\textbf{62.5} & 6.4/\textbf{10.0} & 75.2/84.4 & 47.2/57.0 & 30.2/37.7 \\
\rowcolor{ssaBlue}
SSA (ours) &  & 15.8/\textbf{30.0} & \textbf{13.3}/\textbf{20.0} & \textbf{12.8}/\textbf{16.7} & 48.3/60.0 & \textbf{6.9}/\textbf{10.0} & \textbf{75.6}/\textbf{84.6} & \textbf{48.3}/\textbf{59.3} & \textbf{31.6}/\textbf{40.1} \\
\midrule
\rowcolor{teacherGray}
Teacher & \multirow{5}{*}{32B-RL} & 28.3/36.7 & 20.0/26.7 & 16.9/26.7 & 70.0/82.5 & 10.8/16.7 & 85.0/92.4 & 61.5/70.9 & 41.8/50.4 \\
OPD &  & 12.9/20.0 & 10.9/\textbf{16.7} & 9.6/13.3 & 44.7/57.5 & 4.4/6.7 & 71.6/78.2 & 43.0/51.8 & 28.2/34.9 \\
ExOPD &  & 11.7/20.0 & 5.6/13.3 & 7.8/\textbf{13.3} & \textbf{50.6}/\textbf{65.0} & 5.3/6.7 & 72.7/\textbf{83.8} & 43.0/54.6 & 28.1/36.7 \\
Uni-OPD &  & \textbf{15.0}/\textbf{26.7} & 10.0/\textbf{16.7} & \textbf{10.6}/\textbf{13.3} & 44.6/57.5 & 4.4/6.7 & 71.8/80.8 & 43.8/55.8 & 28.6/36.8 \\
OPDVR &  & 12.5/23.3 & 10.6/\textbf{16.7} & 9.4/\textbf{13.3} & 43.8/52.5 & 5.6/\textbf{10.0} & 73.1/83.0 & 44.1/55.8 & 28.4/36.4 \\
\rowcolor{ssaBlue}
SSA (ours) &  & \textbf{15.0}/23.3 & \textbf{12.8}/\textbf{16.7} & 9.7/\textbf{13.3} & 48.3/62.5 & \textbf{5.8}/\textbf{10.0} & \textbf{73.2}/81.8 & \textbf{44.3}/\textbf{56.4} & \textbf{29.9}/\textbf{37.7} \\
\bottomrule
\end{tabular}
\end{table*}

\begin{table*}[t]
\centering
\small
\caption{Setting 2: Teacher fixed as \textbf{Qwen3-8B-RL}, scaling the student from 4B to 8B. Each cell reports \textbf{avg@12 / modal@12}. \textbf{Bold} indicates the best result per column within the block.}
\label{tab:main_s2}
\begin{tabular}{l|c|cccccccc}
\toprule
\textbf{Method} & \textbf{Student} & \textbf{AIME24} & \textbf{AIME25} & \textbf{AIME26} & \textbf{AMC23} & \textbf{HMMT25} & \textbf{MATH500} & \textbf{Olympiad} & \textbf{Avg.} \\
\midrule

\rowcolor{teacherGray}
Teacher & --- & 31.1/50.0 & 22.2/30.0 & 19.7/23.3 & 68.5/85.0 & 10.0/16.7 & 85.4/92.0 & 62.2/70.1 & 42.7/52.4 \\
\midrule
Student & \multirow{6}{*}{4B} & 19.8/36.7 & 17.3/23.3 & 16.4/23.3 & 60.1/67.5 & 10.3/13.3 & 80.5/87.6 & 54.4/63.8 & 37.0/45.1 \\
OPD &  & 20.8/36.7 & 16.1/13.3 & 13.8/16.7 & 66.8/85.0 & 8.6/13.3 & 82.1/88.8 & 55.5/63.2 & 37.7/45.3 \\
ExOPD &  & 23.9/\textbf{40.0} & \textbf{20.6}/\textbf{30.0} & 15.6/23.3 & 66.0/80.0 & 10.6/13.3 & 83.6/90.4 & 57.9/67.8 & 39.7/49.3 \\
Uni-OPD &  & 23.9/33.3 & 18.6/23.3 & 13.3/16.7 & 69.0/80.0 & 8.3/13.3 & 83.8/90.4 & 57.4/66.2 & 39.2/46.2 \\
OPDVR &  & 23.6/36.7 & 18.1/23.3 & 15.0/20.0 & 67.7/80.0 & \textbf{13.6}/\textbf{20.0} & 83.4/90.8 & 57.6/67.0 & 39.9/48.3 \\
\rowcolor{ssaBlue}
SSA (ours) &  & \textbf{25.6}/\textbf{40.0} & 20.3/\textbf{30.0} & \textbf{19.4}/\textbf{26.7} & \textbf{71.0}/\textbf{87.5} & 13.3/\textbf{20.0} & \textbf{84.9}/\textbf{91.8} & \textbf{58.4}/\textbf{68.2} & \textbf{41.8}/\textbf{52.0} \\
\midrule
Student & \multirow{6}{*}{8B} & 28.1/40.0 & 18.9/26.7 & 16.1/16.7 & 68.8/82.5 & 8.9/13.3 & 84.1/89.8 & 58.9/66.8 & 40.5/48.0 \\
OPD &  & 27.2/40.0 & 19.7/26.7 & 19.2/20.0 & 71.9/90.0 & 12.8/16.7 & 85.7/91.6 & 61.6/69.3 & 42.6/50.6 \\
ExOPD &  & 30.8/46.7 & 23.1/40.0 & 16.7/13.3 & 71.2/85.0 & 10.8/13.3 & 86.8/92.0 & 61.8/70.7 & 43.0/51.6 \\
Uni-OPD &  & 31.1/40.0 & 21.9/30.0 & 17.8/20.0 & 68.1/87.5 & 11.4/13.3 & 86.1/92.2 & 61.3/69.9 & 42.5/50.4 \\
OPDVR &  & 29.4/43.3 & 20.8/30.0 & 20.8/26.7 & 67.9/87.5 & 13.9/13.3 & 86.0/91.6 & 61.8/70.5 & 42.9/51.8 \\
\rowcolor{ssaBlue}
SSA (ours) &  & \textbf{52.8}/\textbf{63.3} & \textbf{37.5}/\textbf{46.7} & \textbf{40.0}/\textbf{50.0} & \textbf{87.9}/\textbf{95.0} & \textbf{24.7}/\textbf{30.0} & \textbf{92.3}/\textbf{95.6} & \textbf{73.3}/\textbf{79.4} & \textbf{58.4}/\textbf{65.7} \\
\bottomrule
\end{tabular}
\end{table*}

\begin{table*}[t]
\centering
\small
\caption{Ablation study on SSA components. Each cell reports \textbf{avg@12 / modal@12}. \textbf{Bold} indicates the best result per column within each setting block. Full SSA corresponds to the main experiment results for reference.}
\label{tab:ablation}
\begin{tabular}{l|l|cccccccc}
\toprule
\textbf{Method} & \textbf{Setting} & \textbf{AIME24} & \textbf{AIME25} & \textbf{AIME26} & \textbf{AMC23} & \textbf{HMMT25} & \textbf{MATH500} & \textbf{Olympiad} & \textbf{Avg.} \\
\midrule
\rowcolor{ssaBlue}
Full SSA & \multirow{6}{*}{\shortstack{4B-RL\\$\downarrow$\\1.7B}} & \textbf{19.7}/\textbf{40.0} & \textbf{16.4}/20.0 & \textbf{14.4}/16.7 & 49.6/60.0 & \textbf{7.2}/\textbf{10.0} & 75.8/83.4 & 48.9/\textbf{61.1} & \textbf{33.1}/\textbf{41.6} \\
w/o adaptive &  & 15.5/26.7 & 14.0/20.0 & 12.1/\textbf{20.0} & 51.5/62.5 & 6.7/\textbf{10.0} & 73.8/84.4 & 47.7/59.1 & 31.7/40.4 \\
w/o gating &  & 14.2/26.7 & 11.2/\textbf{23.3} & 10.1/13.3 & 48.7/65.0 & 5.9/3.3 & 73.5/83.6 & 46.2/55.7 & 30.0/38.7 \\
KL-to-orig & & 17.5/26.7 & 13.9/16.7 & 12.8/16.7 & 50.6/\textbf{67.5} & 5.8/\textbf{10.0} & \textbf{76.5}/84.6 & 49.5/59.3 & 32.4/40.2 \\
SPOD & & 18.1/26.7 & 13.8/20.0 & 10.3/13.3 & \textbf{51.9}/\textbf{67.5} & 6.7/6.7 & 75.7/\textbf{86.6} & \textbf{49.7}/59.7 & 32.3/40.1 \\
\midrule
\rowcolor{ssaBlue}
Full SSA & \multirow{6}{*}{\shortstack{8B-RL\\$\downarrow$\\1.7B}} & \textbf{15.8}/30.0 & 13.3/20.0 & \textbf{12.8}/\textbf{16.7} & 48.3/60.0 & \textbf{6.9}/\textbf{10.0} & 75.6/\textbf{84.6} & \textbf{48.3}/\textbf{59.3} & \textbf{31.6}/\textbf{40.1} \\
w/o adaptive &  & 15.5/\textbf{33.3} & \textbf{13.8}/16.7 & 9.7/13.3 & 47.0/\textbf{62.5} & 5.2/6.7 & 73.8/83.6 & 45.9/55.2 & 30.1/38.8 \\
w/o gating &  & 12.7/26.7 & \textbf{13.8}/\textbf{23.3} & 7.2/13.3 & 47.6/\textbf{62.5} & 5.8/6.7 & 72.7/82.6 & 46.0/58.3 & 29.4/39.1 \\
KL-to-orig & & 14.7/23.3 & 12.8/16.7 & 11.1/\textbf{16.7} & \textbf{50.4}/60.0 & \textbf{6.9}/\textbf{10.0} & \textbf{75.7}/83.6 & 48.1/57.4 & 31.4/38.2 \\
SPOD & & 14.7/26.7 & 13.3/\textbf{23.3} & 10.6/13.3 & 50.0/60.0 & \textbf{6.9}/\textbf{10.0} & 75.5/83.8 & 48.2/55.7 & 31.3/39.0 \\
\midrule
\rowcolor{ssaBlue}
Full SSA & \multirow{6}{*}{\shortstack{8B-RL\\$\downarrow$\\8B}} & \textbf{52.8}/63.3 & 37.5/46.7 & 40.0/50.0 & 87.9/\textbf{95.0} & \textbf{24.7}/30.0 & \textbf{92.3}/\textbf{95.6} & \textbf{73.3}/\textbf{79.4} & \textbf{58.4}/65.7 \\
w/o adaptive &  & 47.8/56.7 & \textbf{37.8}/\textbf{50.0} & 36.9/\textbf{53.3} & 86.9/92.5 & 22.5/33.3 & 91.9/\textbf{95.6} & 72.4/79.0 & 56.6/\textbf{65.8} \\
w/o gating &  & 31.4/46.7 & 22.8/23.3 & 21.7/33.3 & 72.9/87.5 & 10.8/20.0 & 86.8/92.4 & 63.4/72.7 & 44.3/53.7 \\
KL-to-orig & & 50.3/\textbf{66.7} & 35.0/46.7 & \textbf{40.6}/\textbf{53.3} & 86.5/\textbf{95.0} & 20.3/23.3 & 91.8/95.2 & 72.3/78.2 & 56.7/65.5 \\
SPOD & & 50.3/56.7 & 35.6/46.7 & 40.0/50.0 & \textbf{88.5}/\textbf{95.0} & 20.3/\textbf{36.7} & 91.1/\textbf{95.6} & 72.4/78.6 & 56.9/65.6  \\
\bottomrule
\end{tabular}
\end{table*}

\noindent\textbf{Baselines and Evaluation Metrics.}
We compare our method against four on-policy distillation baselines: OPD~\cite{rethinkingopd}, ExOPD~\cite{exopd}, Uni-OPD~\cite{uniopd}, and OPDVR~\cite{opdvr}. In addition, the concurrent work SPOD~\cite{beyondteacher} shares related motivation of protecting successful student choices (formulated with turn-level forward-KL for multi-turn agents), we adapt its mechanism to our token-level reverse-KL framework and include it in the ablation study for a controlled comparison. For evaluation, we sample $n=12$ responses per problem at temperature $1.0$ with $\text{top-}p=1.0$. We report two metrics: \emph{avg@12}, the average per-sample accuracy; and \emph{modal@12}, the accuracy of the most frequent answer per problem. To quantify capability changes, let $s_i^{(0)}, s_i \in [0, 1]$ denote the score of problem $i$ before and after distillation. Given the initially solved subset $\mathcal{S}_+ = \{i \mid s_i^{(0)} > 0\}$ and unsolved subset $\mathcal{S}_- = \{i \mid s_i^{(0)} = 0\}$, we define the degradation rate and acquisition rate as:
\begin{equation}
\begin{aligned}
    \mathrm{Deg} &= \frac{1}{|\mathcal{S}_+|}\!\sum_{i \in \mathcal{S}_+}\!\max\!\big(0,\, s_i^{(0)} - s_i\big), \\
    \mathrm{Acq} &= \frac{1}{|\mathcal{S}_-|}\!\sum_{i \in \mathcal{S}_-}\!\max\!\big(0,\, s_i - s_i^{(0)}\big).
\end{aligned}
\label{eq:deg_acq}
\end{equation}

\noindent\textbf{Training Details.}
All models are from the Qwen3-Instruct series~\cite{qwen3}.
Before distillation, each teacher model is first reinforced via GRPO~\cite{rlvrdeepseekmath,deepseekr1}
on chosen training dataset for 3 epochs. For all distillation runs, we train the student for 3 epochs, selecting DAPO-Math-17K or DeepMath as the training set depending on experimental setting. The temperature parameter $\tau$ is set to 1 as default. All models' training and inference are conducted with think mode turned off. The specific training parameters are provided in Appendix~\ref{app:traindetail}.

\subsection{Main Results}

\noindent\textbf{Distillation Performance.}
We conduct experiments using DAPO-Math-17K as training dataset under two settings:
\begin{itemize}[leftmargin=*, itemsep=2pt, topsep=2pt]
    \item \textbf{Fixed student, scaling teacher}: the student is fixed at Qwen3-1.7B
    while the teacher is scaled from Qwen3-4B-RL, Qwen3-8B-RL and Qwen3-32B-RL, progressively widening the capability gap.
    \item \textbf{Scaling student, fixed teacher}: the teacher is fixed at Qwen3-8B-RL while student is scaled from Qwen3-4B to Qwen3-8B, narrowing the gap from the student side.
\end{itemize}

Across all settings, SSA achieves the highest average accuracy among baselines with avg@12 and modal@12, and obtains the largest performance gains on the majority of benchmarks, demonstrating that selectively reducing insignificant distillation pressure not only preserves existing capabilities but also allows the student to more effectively absorb beneficial knowledge from teacher.

When fixing the student as Qwen3-1.7B and scaling the teacher from 4B to 32B, we observe a counterintuitive trend: larger teachers yield diminishing returns, the 32B-RL teacher attains lower benchmark accuracy than 8B-RL, so its performance reflects both teacher quality and the larger model-size gap. However, the same decline already appears when moving from 4B-RL to 8B-RL, where 8B-RL is stronger on both datasets and persists across original teachers of increasing scale (Appendix~\ref{app:teacher_quality}). We attribute this to the widening distribution gap between teacher and student: a larger teacher tends to assign lower probabilities to tokens the student has already mastered, producing more at-risk tokens and thus more harmful supervision. Without protection, these conflicts erode the student's existing competence. SSA mitigates this effect by attenuating distillation pressure at these conflicting positions, allowing the student to better absorb beneficial signals across teacher scales while avoiding capability degradation.

When fixing the teacher as Qwen3-8B-RL and using Qwen3-8B as the student (same-architecture), SSA achieves substantially larger gains than in cross-architecture settings: while all baselines saturate near the teacher's performance, SSA surpasses the teacher itself. We attribute this to the synergy between architectural alignment and SSA. Because the student and teacher share an identical representation space with minimal baseline conflict, SSA selectively shields the student's extended derivation and self-verification steps on correct trajectories from the concise teacher's reverse-KL suppression, enabling spontaneous reasoning expansion at inference time. We provide a detailed analysis of response length, ablations, and reasoning quality in Appendix~\ref{app:same_arch}.

\noindent\textbf{Ablation study.}
We compare SSA against four variants in Table~\ref{tab:ablation}. w/o adaptive replaces the adaptive anchoring strength $\beta_t = \delta_t / (\delta_t + \tau)$ with a fixed coefficient $1$, which means once a teacher-student conflict is detected, the teacher's guidance at that token is fully blocked. w/o gating removes the trajectory-level activation criterion, applying anchoring on all trajectories regardless of correctness. KL-to-orig retains the same trajectory gating and token-level conflict detection for a fair comparison, but pulls the student back toward its original distribution without accounting for capability changes that distillation brings. Rather than smoothly attenuating the teacher's pressure, SPOD~\cite{beyondteacher} fully blocks the teacher on conflicting tokens and actively boosts the student's probability whenever it falls below $0.5$. All variants share the same training configuration as the main experiments: DAPO-Math-17K as the training dataset, 3 training epochs, and evaluations on 7 benchmarks at temperature 1.0.

We find that removing gating causes the most significant decline among all variants. Without gating, anchoring is applied on all trajectories including incorrect ones, where the student's behavior warrants correction rather than protection, thus resisting the teacher's guidance on the student. Furthermore, replacing the conflict-proportional strength with a fixed coefficient also causes degradation, as fully blocking the teacher at every conflicting token discards beneficial refinement signals even when the conflict is mild. In addition, even under the same selective gating on correct trajectories, KL-to-orig still underperforms SSA: because it anchors to the original model rather than the current student policy, it fails to account for capabilities newly acquired during distillation. Finally, SPOD's hard masking drops mild refinements, while its probability floor reverses updates on low-probability tokens.

\begin{figure*}[t]
\centering
    \begin{subfigure}[b]{0.24\textwidth}
        \centering
        \includegraphics[width=\columnwidth]{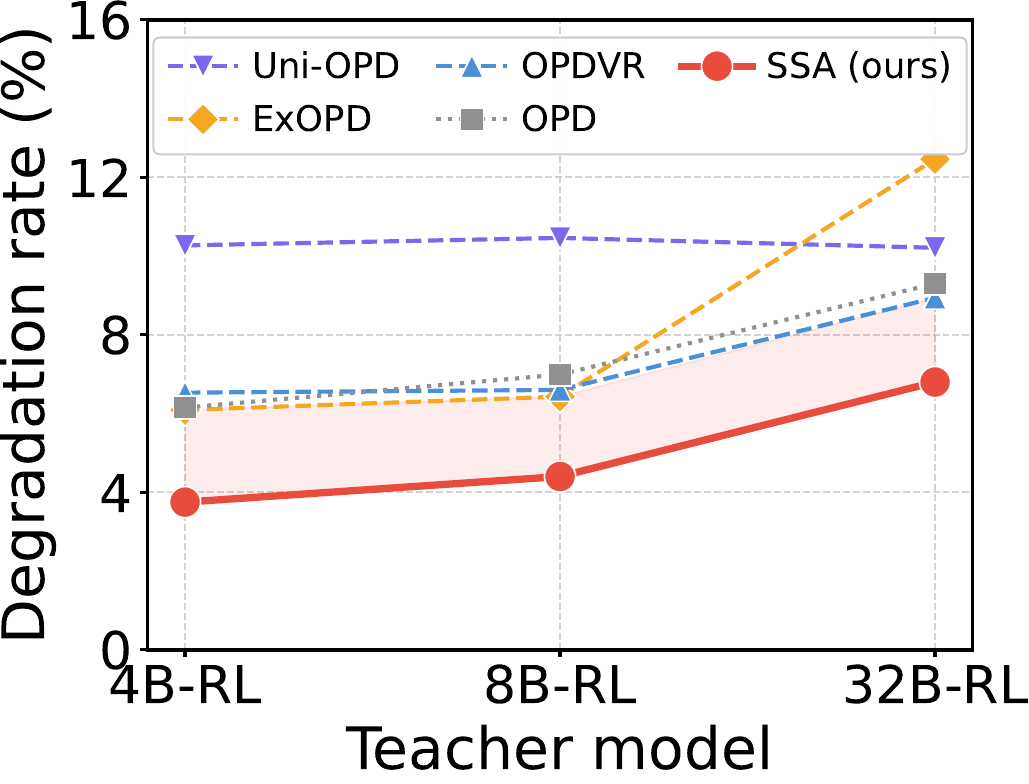}
        \caption{Avg@12.}
        \label{fig:degradation_a}
    \end{subfigure}
    \hfill
    \begin{subfigure}[b]{0.24\textwidth}
        \centering
        \includegraphics[width=\columnwidth]{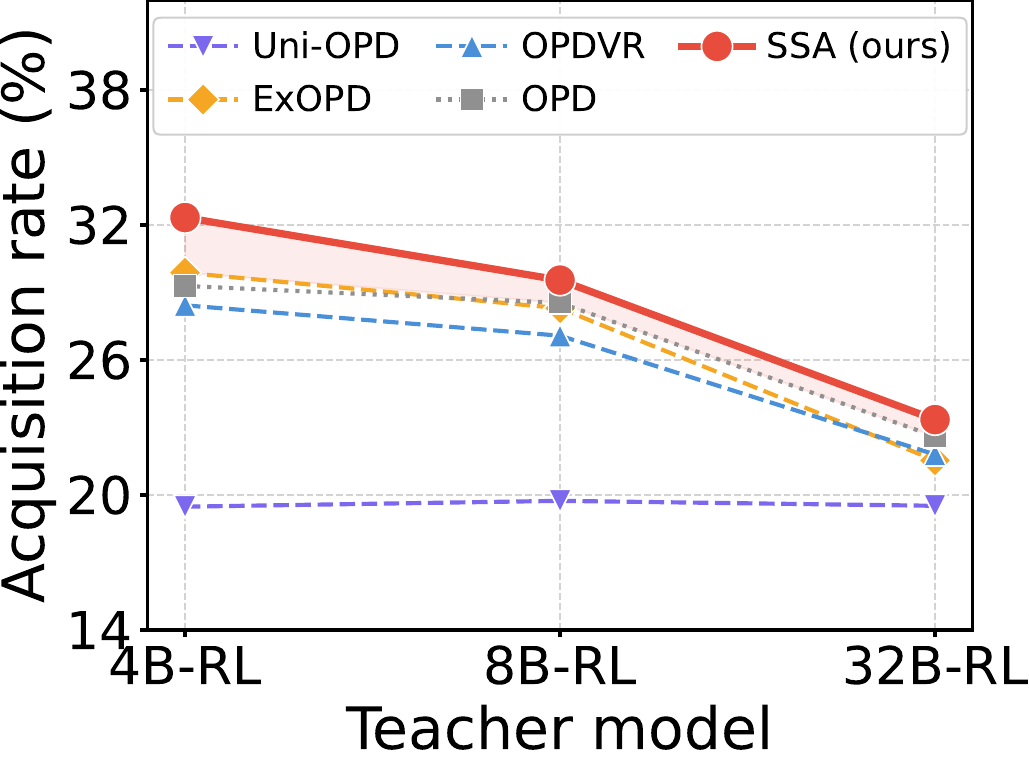}
        \caption{Avg@12.}
        \label{fig:degradation_c}
    \end{subfigure}
    \hfill
    \begin{subfigure}[b]{0.24\textwidth}
        \centering
        \includegraphics[width=\columnwidth]{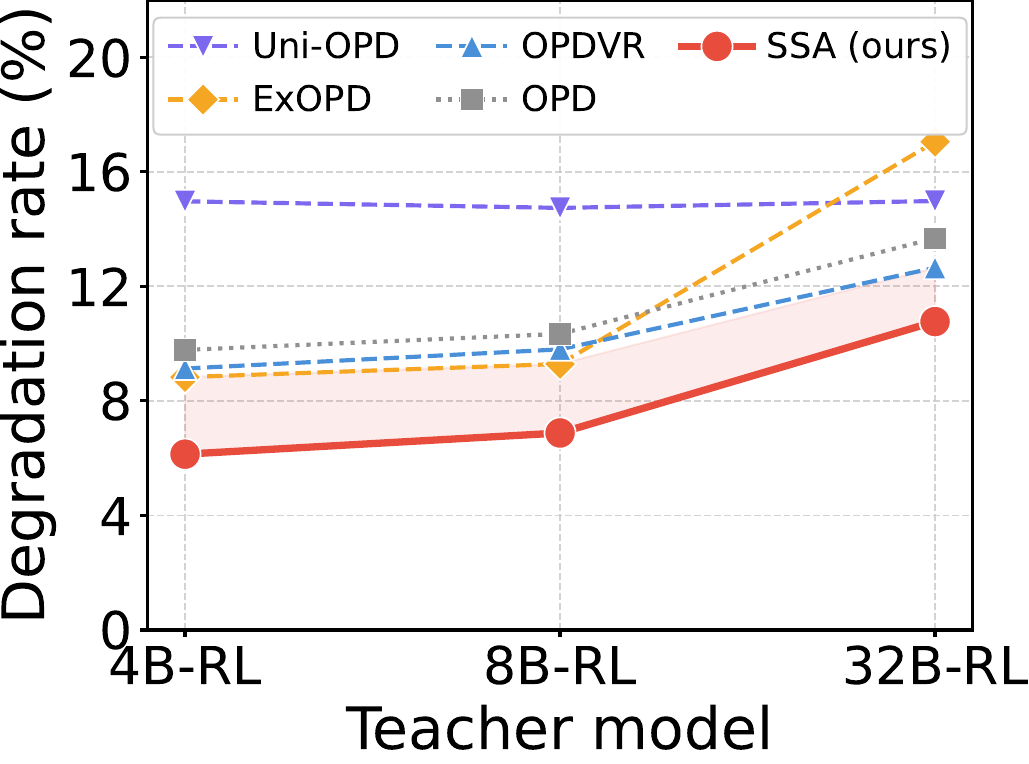}
        \caption{Modal@12.}
        \label{fig:degradation_b}
    \end{subfigure}
    \hfill
    \begin{subfigure}[b]{0.24\textwidth}
        \centering
        \includegraphics[width=\columnwidth]{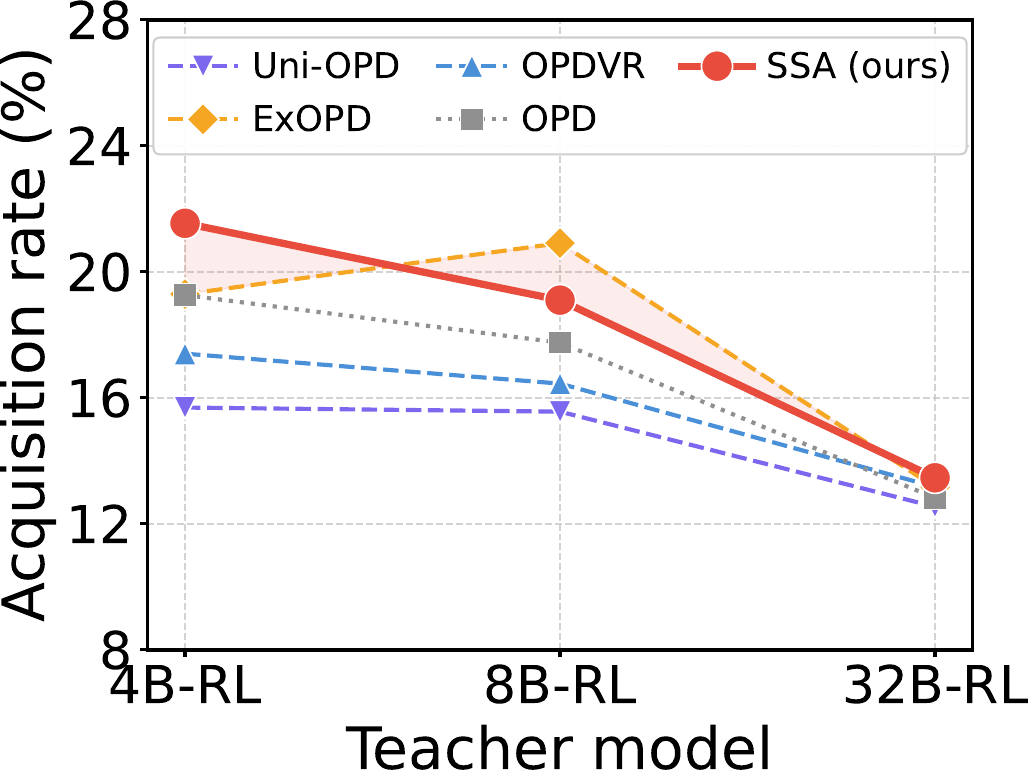}
        \caption{Modal@12.}
        \label{fig:degradation_d}
    \end{subfigure}
\caption{Degradation rate ($\downarrow$) and acquisition rate ($\uparrow$) under two metrics with fixed 1.7B student across teacher sizes.}
\vspace{-2ex}
\label{fig:degradation}
\end{figure*}

\subsection{Discussion}

\noindent\textbf{Degradation and acquisition rate analysis.}
We analyze the student capacity on the DAPO-Math-17K training set in terms of degradation and acquisition rate. These two metrics quantify the erosion of existing competence and the gains of new knowledge after distillation. We fix the student with 1.7B and scale the teacher size, results are shown in Figure~\ref{fig:degradation}. We can find that SSA achieves the lowest degradation rate and the highest acquisition rate across all teacher sizes, confirming that adaptive anchoring preserves the student's existing competence while facilitating knowledge gain. We further evaluate these two metrics on unseen test benchmarks in Table~\ref{tab:test_deg_acq}, we define the initially mastered subset as problems solved in at least $10/12$ rollouts in terms of avg@12, then measure the fraction of problems in that fall below this threshold after distillation (degradation) and the fraction in that reach it (acquisition), and we find the exact same trend holds on unseen benchmarks. The observed results reflect genuine capability changes rather than random sampling fluctuations.

\begin{table}[t]
\centering
\small
\caption{Degradation and acquisition rates on the unseen 7-benchmark test set (Qwen3-1.7B student). }
\label{tab:test_deg_acq}
\begin{tabular}{lcccc}
\toprule
 & \multicolumn{2}{c}{\textbf{Degradation ($\downarrow$)}} & \multicolumn{2}{c}{\textbf{Acquisition ($\uparrow$)}} \\
\cmidrule(lr){2-3} \cmidrule(lr){4-5}
\textbf{Teacher} & \textbf{OPD} & \textbf{SSA} & \textbf{OPD} & \textbf{SSA} \\
\midrule
Qwen3-4B-RL  & 6.4  & \textbf{6.1}  & 9.2 & \textbf{9.7} \\
Qwen3-8B-RL  & 9.5  & \textbf{6.9}  & 6.7 & \textbf{8.8} \\
Qwen3-32B-RL & 12.0 & \textbf{10.8} & 5.7 & \textbf{6.2} \\
\bottomrule
\end{tabular}
\vspace{-2ex}
\end{table}

\begin{table}[t]
\centering
\small
\caption{Results trained on \textbf{DeepMath}, averaged over 7 benchmarks. \textbf{Bold} indicates the best result per setting.}
\label{tab:dmath}
\begin{tabular}{l|c|cc}
\toprule
\textbf{Method} & \textbf{Setting} & \textbf{Avg@12} & \textbf{Modal@12} \\
\midrule
Vanilla OPD & \multirow{5}{*}{\shortstack{8B-RL\\$\downarrow$\\1.7B}} & 30.1 & 35.3 \\
OPDVR &  & 31.4 & 39.7 \\
ExOPD &  & 33.0 & 41.1 \\
Uni-OPD &  & 31.7 & 41.5 \\
\rowcolor{ssaBlue}
SSA (ours) &  & \textbf{34.4} & \textbf{44.0} \\
\midrule
Vanilla OPD & \multirow{5}{*}{\shortstack{8B-RL\\$\downarrow$\\8B}} & 44.9 & 51.5 \\
OPDVR &  & 44.7 & 55.0 \\
ExOPD &  & 45.2 & 51.7 \\
Uni-OPD &  & 43.5 & 52.6 \\
\rowcolor{ssaBlue}
SSA (ours) &  & \textbf{70.2} & \textbf{78.0} \\
\bottomrule
\end{tabular}
\vspace{-2ex}
\end{table}

\noindent\textbf{Generalization across training data.} 
To verify that SSA is not specific to a particular training dataset, we replace DAPO-Math-17K with DeepMath and repeat the distillation experiments. The teacher is 8B, which is first reinforced with GRPO on DeepMath, and then used to distill into two students: 1.7B (cross-arch) and 8B (same-arch). As shown in Table~\ref{tab:dmath}, SSA outperforms baselines under both settings. We again observe that same-architecture distillation yields larger gains than cross-architecture distillation , matching with trend in main experiments. We provide further exploration in the Appendix~\ref{deepmathresults} and~~\ref{deepmathresults2}.

\begin{figure*}[t]
\centering
    \begin{subfigure}[b]{0.245\textwidth}
        \centering
        \includegraphics[width=\columnwidth]{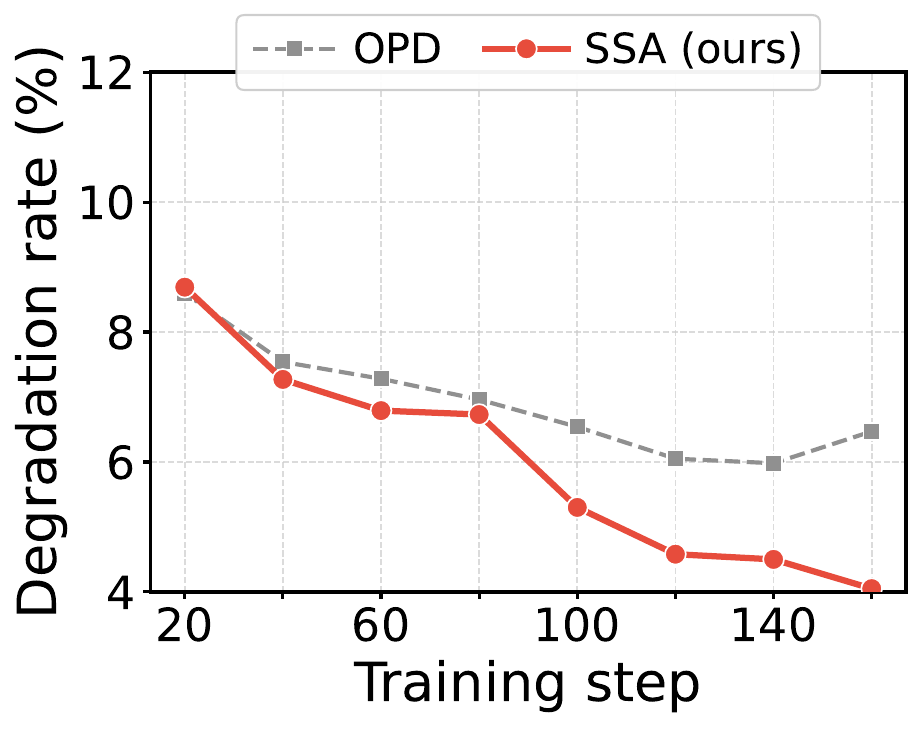}
        \caption{4B-RL to 1.7B.}
        \label{fig:dynamic_4b17b_avg_deg}
    \end{subfigure}
    \hfill
    \begin{subfigure}[b]{0.245\textwidth}
        \centering
        \includegraphics[width=\columnwidth]{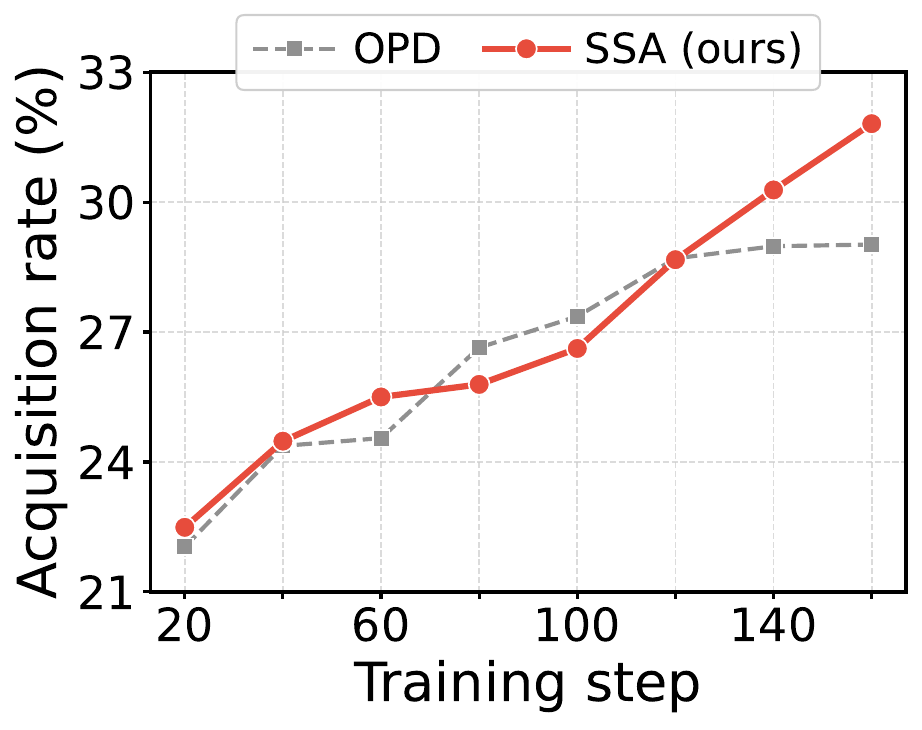}
        \caption{4B-RL to 1.7B.}
        \label{fig:dynamic_4b17b_acq}
    \end{subfigure}
    \hfill
    \begin{subfigure}[b]{0.245\textwidth}
        \centering
        \includegraphics[width=\columnwidth]{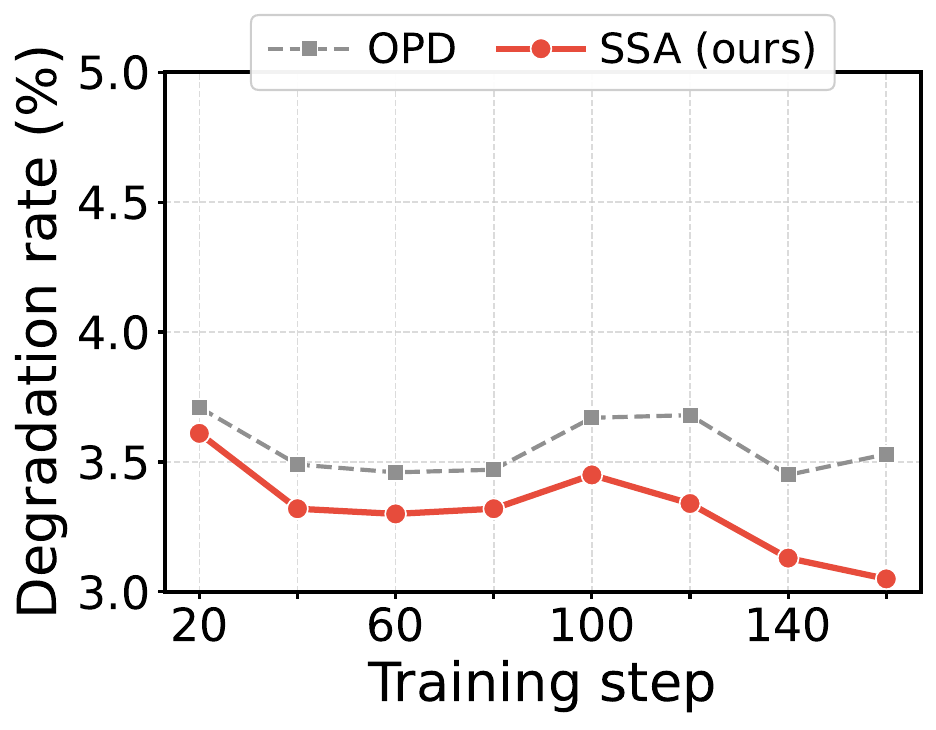}
        \caption{8B-RL to 4B.}
        \label{fig:dynamic_8b17b_avg_deg}
    \end{subfigure}
    \hfill
    \begin{subfigure}[b]{0.245\textwidth}
        \centering
        \includegraphics[width=\columnwidth]{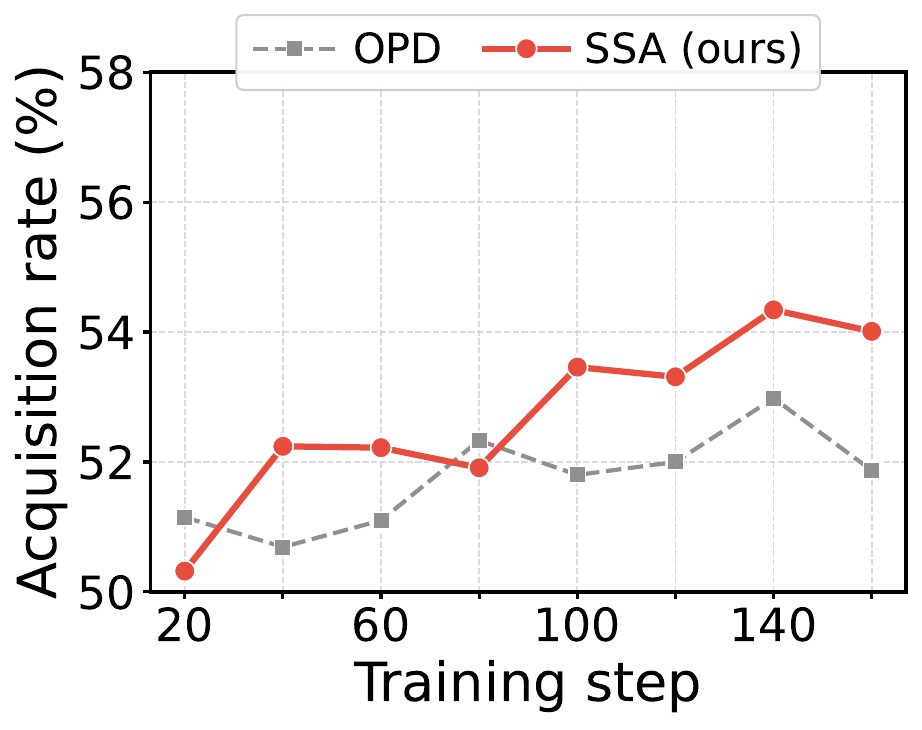}
        \caption{8B-RL to 4B.}
        \label{fig:dynamic_8b17b_avg_acq}
    \end{subfigure}
\caption{Training dynamic of two distillation settings in terms of Avg@12.}
\vspace{-2ex}
\label{fig:dynamic}
\end{figure*}

\noindent\textbf{Training dynamic analysis.}
We track the degradation and acquisition rates throughout training for two settings under the avg@12 metric, the results are shown in Figure~\ref{fig:dynamic}. First, SSA's degradation rate starts at a similar level to OPD but drops at a faster pace, with the gap widening as training progresses. This means that the protective effect of adaptive anchoring is not a early-stage benefit but accumulates over time. Second, on the acquisition rate, SSA closely tracks OPD in the early steps but pulls ahead in the later stages, indicating that preserving existing competence does not impede new knowledge absorption; on the contrary, by preventing capability erosion, the student remains better positioned to absorb beneficial teacher's guidance as training proceeds. Finally, in the larger-scale setting (8B-RL to 4B), both methods exhibit greater fluctuation, yet SSA's degradation curve descends more smoothly, suggesting that adaptive anchoring also contributes to training stability by moderating harmful gradient signals at conflicting tokens.

\begin{figure}[t]
\centering
    \begin{subfigure}[b]{0.49\columnwidth}
        \centering
        \includegraphics[width=\columnwidth]{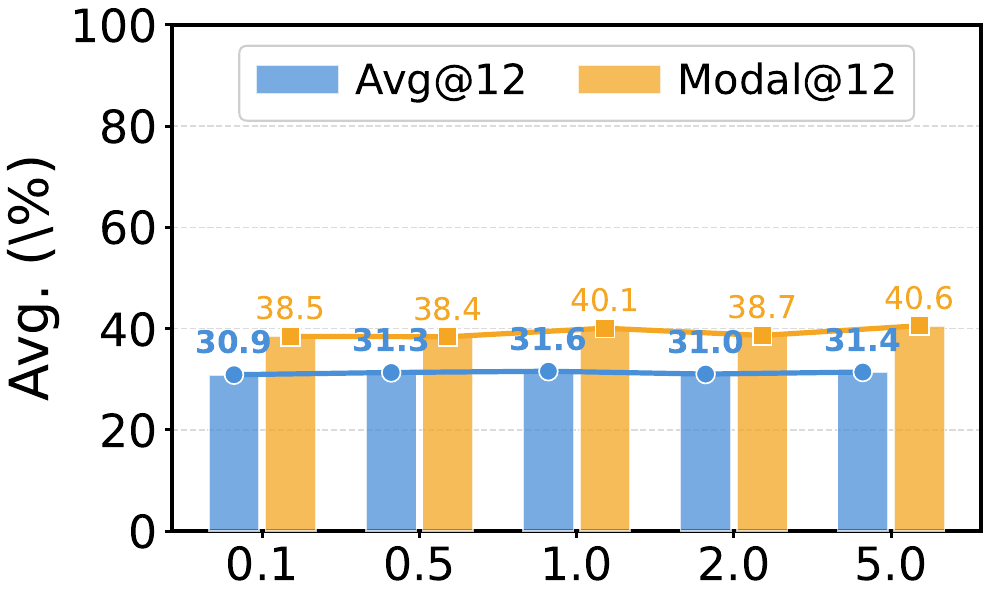}
        \caption{8B-RL to 1.7B setting.}
        \label{fig:tau_8b_17b}
    \end{subfigure}
    \hfill
    \begin{subfigure}[b]{0.49\columnwidth}
        \centering
        \includegraphics[width=\columnwidth]{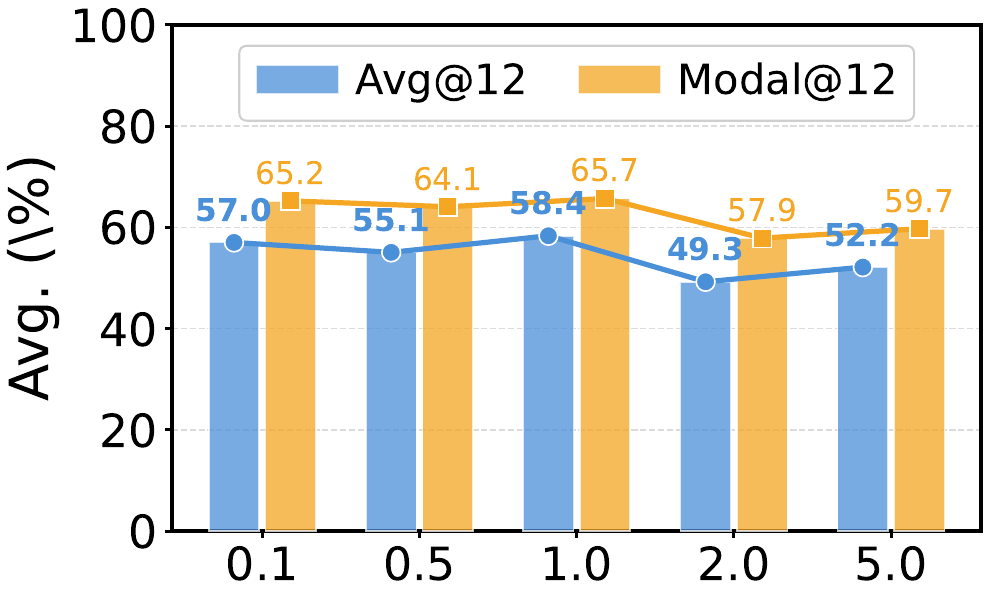}
        \caption{8B-RL to 8B setting.}
        \label{fig:tau_8b_8b}
    \end{subfigure}
\caption{Sensitivity analysis of $\tau$ on two settings. Bars show avg. results of avg@12 and modal@12 across 7 benchmarks.}
\vspace{-4ex}
\label{fig:tau_sweep}
\end{figure}

\noindent\textbf{Sensitivity study.}
We examine the sensitivity of SSA to the anchor coefficient $\tau$ across two settings. In cross-architecture distillation (8B-RL to 1.7B), SSA is insensitive to $\tau$, it is presented that performance remains stable across a wide range of values, indicating that the adaptive mechanism does not require careful tuning. However, when $\tau$ is set excessively large, we observe a noticeable performance drop when teacher--student gap is relatively tiny (8B-RL to 8B). This is because a large $\tau$ drives $\beta_t = \delta_t / (\delta_t + \tau)$ toward zero, effectively disabling the anchoring mechanism and reducing SSA to standard OPD, causing the capability degradation that SSA is designed to prevent to resurface.

\begin{figure}[t]
\centering
\includegraphics[width=0.95\columnwidth]{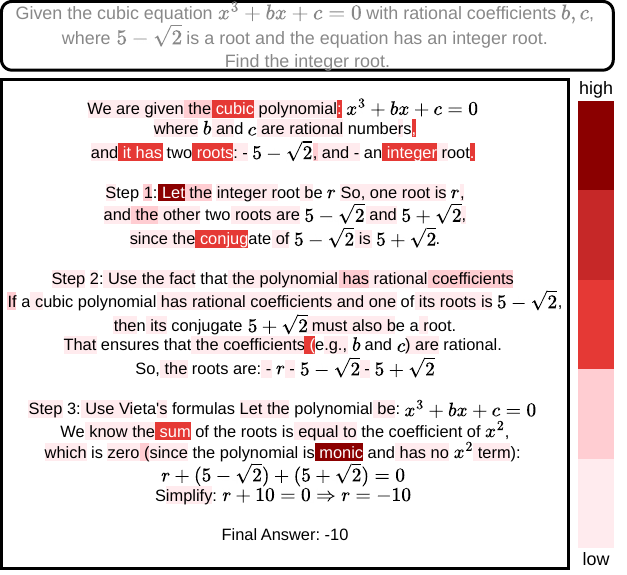}
\caption{Token-level teacher student conflict on a correct student trajectory. The problem is shown at top; the student's reasoning trace is displayed below. Highlighted tokens where the teacher assigns lower probability than the student with deeper red indicating larger conflict magnitude.}
\label{fig:conflictcase}
\vspace{-4ex}
\end{figure}

\noindent\textbf{Visualization.}
To illustrate where SSA provides protection, we visualize the per-token teacher-student conflict on a correct student trajectory in Figure~\ref{fig:conflictcase}. The conflict magnitude measures how much less the teacher favors a token than the student, with darker red indicating larger conflict. We observe that strong conflicts arise both at critical reasoning decision points, such as tokens introducing variable assignments (\emph{``Let''}), invoking conjugate-root arguments (\emph{``conjug''}), or identifying polynomial properties (\emph{``monic''}, \emph{``sum''}), and at student-specific phrasing and structural cues. At these positions, indiscriminate alignment pushes the teacher to suppress choices the student already handles reliably, risking disruption of an otherwise coherent solution path. By localizing high-conflict tokens and applying proportional anchoring resistance, SSA protects the student's key reasoning steps and native expression flow while retaining beneficial refinement signals elsewhere.

\begin{figure*}[t]
\centering
\includegraphics[width=0.93\textwidth]{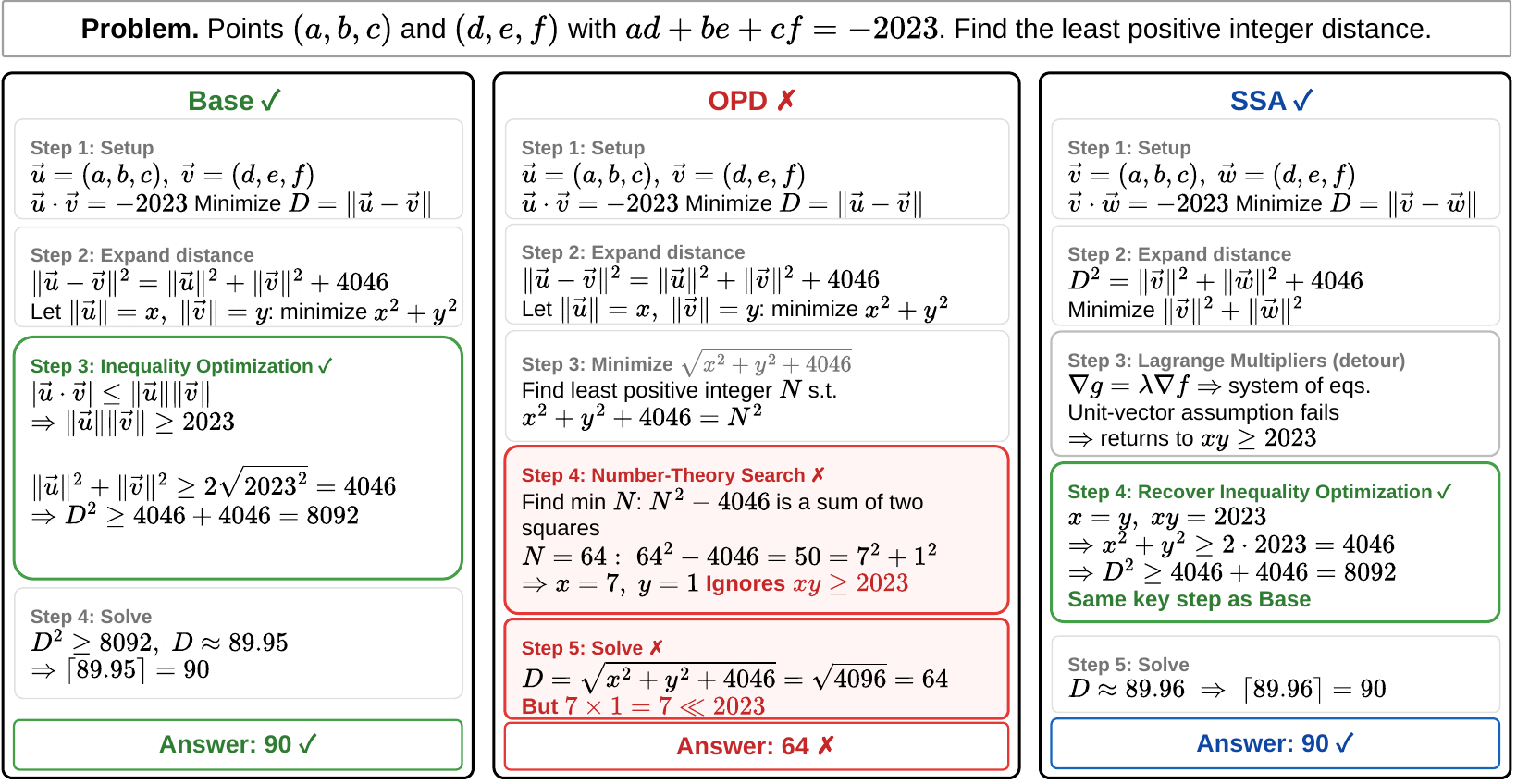}
\caption{Case study. OPD causes the student to diverge from a correct reasoning path at a critical step, while SSA preserves the key step and reaches the correct answer.}
\label{fig:case_study}
\vspace{-2ex}
\end{figure*}

Figure~\ref{fig:case_study} compares reasoning trajectories on a problem the student model solves correctly before distillation. After distillation, OPD diverges at a critical step and arrives at a wrong answer, whereas SSA retains the key reasoning steps similar to student model and reaches the correct result. Both the student model and SSA follow a sound optimization-based reasoning path; OPD instead diverges to an unconstrained search that ignores a critical problem constraint, yielding invalid intermediate results. This divergence shows that OPD's indiscriminate token-level alignment can overwrite otherwise correct reasoning, while SSA preserves the student's existing strategy. More visualization results are provided in Appendix~\ref{case}.

\section{Related Works}

\noindent\textbf{Knowledge Distillation for LLM.}
Knowledge distillation for LLM mainly follows two directions. Offline distillation trains the student on a fixed dataset generated by the teacher, where distribution mismatch between teacher's and student's own reasoning can limit effectiveness~\cite{kdllm,kdllmsurvey,distillingreasoning,distillingsbs,reasoningteacher}. OPD addresses this by sampling trajectories from the student and supervising with the teacher's per-token distribution, ensuring that learning is grounded in the student's own reasoning process. A shared assumption is that teacher's distribution is uniformly beneficial. This is violated when the student produces correct behavior, as enforcing alignment with the teacher may suppress what the student does well rather than improve it. Existing OPD variants refine the distillation signal but do not explicitly preserve the student's existing strengths~\cite{opd1,uniopd,opdvr,exopd}.

\noindent\textbf{On-Policy Distillation.}
OPD supervises the student on its own rollouts with a fixed teacher~\cite{surveyopd,opd1,qwen3}, establishing itself as a key post-training paradigm. Beyond strong-to-weak distillation, it has been extended to merge multi-domain experts into a single model and adapted to multimodal settings~\cite{mopd,counteractionmopd,deepseekv4}. 

Follow-up work has primarily focused on optimization against the student-teacher capability gap~\cite{trustopd,scalingopd,oprd,entropyopd}, which still pushes full alignment toward the teacher without protecting existing competence. More closely related, recent verifier-guided methods modulate supervision using task outcomes: OPDVR~\cite{opdvr} enforces symmetric sign alignment via hard ReLU clipping on both correct and incorrect trajectories, AOPD~\cite{teacherfollow} weights forward-KL teacher actions by multi-rollout counterfactual advantages, and SPOD~\cite{beyondteacher} combines turn-level hard masking with a probability floor to preserve overshoot in multi-turn agents. Our work takes a distinct approach for single-rollout reverse-KL reasoning: keeping dense teacher supervision intact on failed trajectories while applying non-reversing self-anchoring strictly to teacher-disfavored tokens on correct rollouts.

\noindent\textbf{Forgetting in Model Training.}
The forgetting of previously acquired capabilities when learning new objectives is studied in model continual learning and self-improvement~\cite{continualllm,zeroflow,continualgui,lensthrough}. In OPD, forgetting does not arise from new task objectives but from the teacher's distillation signal itself, which overrides the student's correct behavior on its own generated trajectories. This makes general continual learning solutions inapplicable.

\section{Conclusion}
We introduce SSA, a method that protects the student's existing competence during OPD. SSA activates on correct trajectories and detects token-level conflicts, where teacher suppresses tokens the student has chosen well, and applies adaptive anchoring resistance proportional to the conflict magnitude to attenuate distillation pressure. Experiments across multiple configurations and benchmarks show that SSA outperforms baselines. Our work suggests that effective distillation requires accounting for the student's own competence, not only the guidance from the teacher, as teacher may erode already mastered capability of student.

\bibliography{ref}
\bibliographystyle{icml2026}

%%%%%%%%%%%%%%%%%%%%%%%%%%%%%%%%%%%%%%%%%%%%%%%%%%%%%%%%%%%%%%%%%%%%%%%%%%%%%%%
%%%%%%%%%%%%%%%%%%%%%%%%%%%%%%%%%%%%%%%%%%%%%%%%%%%%%%%%%%%%%%%%%%%%%%%%%%%%%%%
% APPENDIX
%%%%%%%%%%%%%%%%%%%%%%%%%%%%%%%%%%%%%%%%%%%%%%%%%%%%%%%%%%%%%%%%%%%%%%%%%%%%%%%
%%%%%%%%%%%%%%%%%%%%%%%%%%%%%%%%%%%%%%%%%%%%%%%%%%%%%%%%%%%%%%%%%%%%%%%%%%%%%%%

%%
\newpage        
\appendix       
\onecolumn      
\clearpage
\setcounter{page}{1}
%\maketitlesupplementary
\begin{center}
  {\Large \bf Supplementary Material: Student Decisions Also Matter \\
  in On-Policy Distillation}
  % {\Large \bf Supplementary Material}
\end{center}

\vspace{0.2in}

\section*{Abstract}

We provide seven additional results in the supplementary material:

({\uppercase\expandafter{\romannumeral 1}})~Training and evaluation configurations for teacher GRPO and student distillation.

({\uppercase\expandafter{\romannumeral 2}})~Full benchmark results on the DeepMath training dataset across all settings.

({\uppercase\expandafter{\romannumeral 3}})~Degradation and acquisition rate analysis on DeepMath under two evaluation metrics.

({\uppercase\expandafter{\romannumeral 4}})~Same-architecture distillation results and analysis.

({\uppercase\expandafter{\romannumeral 5}})~Comparison between RL-reinforced and original teacher models in SSA distillation.

({\uppercase\expandafter{\romannumeral 6}})~Additional case studies and token-level conflict visualization.

({\uppercase\expandafter{\romannumeral 7}})~Limitation of this paper.

\section{Training and Evaluation Details}
\label{app:traindetail}

Table~\ref{tab:training_details} summarizes the configurations for teacher GRPO, student distillation, and evaluation. All methods share identical settings within each stage. The teacher is first reinforced via GRPO with rule-based reward, then serves as the reward signal for student distillation. Evaluation uses a longer generation length than training to allow sufficient reasoning space.

\begin{table}[hbtp]
\centering
\small
\caption{Training and evaluation configurations.}
\label{tab:training_details}
\begin{tabular}{lcc}
\toprule
\textbf{Parameter} & \textbf{Teacher GRPO} & \textbf{Student Distillation} \\
\midrule
Learning rate & \multicolumn{2}{c}{$1{\times}10^{-6}$ } \\
Optimizer & \multicolumn{2}{c}{AdamW ($\beta{=}(0.9,0.999)$, wd $0.01$, clip $1.0$)} \\
Precision & \multicolumn{2}{c}{bf16} \\
GPU & \multicolumn{2}{c}{4$\times$H200} \\
Think mode & \multicolumn{2}{c}{Disabled} \\
\midrule
Rollout $n$ & 8 & 1 \\
Mini-batch & 256 prompts & 256 prompts \\
Epochs & 3 & 3 \\
Max prompt / response & 2048 / 8192 & 1024 / 8192 \\
Reward & Rule-based & Teacher model \\
\midrule
\midrule
\multicolumn{3}{c}{\textbf{Evaluation}} \\
\midrule
Samples per problem & \multicolumn{2}{c}{12} \\
Temperature / Top-$p$ & \multicolumn{2}{c}{1.0 / 1.0} \\
Max generation length & \multicolumn{2}{c}{32768} \\
Metrics & \multicolumn{2}{c}{avg@12, modal@12} \\
\bottomrule
\end{tabular}
\end{table}

\begin{table*}[t!]
\centering
\small
\caption{Results trained on \textbf{DeepMath}, Setting 1: Student fixed as \textbf{Qwen3-1.7B}, scaling the teacher. Each cell reports \textbf{avg@12 / modal@12}. \textbf{Bold} indicates the best result per column within each teacher block.}
\label{tab:dmath_s1}
\begin{tabular}{l|l|cccccccc}
\toprule
\textbf{Method} & \textbf{Teacher} & \textbf{AIME24} & \textbf{AIME25} & \textbf{AIME26} & \textbf{AMC23} & \textbf{HMMT25} & \textbf{MATH500} & \textbf{Olympiad} & \textbf{Avg.} \\
\midrule

Student & \multicolumn{1}{c|}{---} & 10.2/20.0 & 5.4/13.3 & 4.9/13.3 & 38.2/47.5 & 4.4/6.7 & 68.0/76.8 & 36.1/52.4 & 23.9/32.9 \\
\midrule
\rowcolor{teacherGray}
Teacher & \multirow{5}{*}{4B-RL} & 28.1/36.7 & 22.8/30.0 & 20.6/26.7 & 74.8/92.5 & 13.3/16.7 & 86.6/91.8 & 62.1/70.3 & 44.0/52.1 \\
Vanilla OPD &  & 19.4/33.3 & 13.9/20.0 & 12.2/16.7 & 52.3/\textbf{77.5} & 6.7/10.0 & 77.5/87.4 & 50.2/60.1 & 33.2/43.6 \\
ExOPD &  & \textbf{22.6}/\textbf{36.7} & \textbf{15.9}/\textbf{26.7} & 10.4/16.7 & \textbf{58.4}/\textbf{77.5} & \textbf{9.8}/10.0 & 78.5/\textbf{88.4} & \textbf{53.3}/63.5 & 35.6/45.6 \\
Uni-OPD &  & 17.5/26.7 & 14.2/20.0 & 11.7/16.7 & 49.8/60.0 & 8.9/13.3 & 76.4/85.8 & 49.4/61.0 & 32.5/40.5 \\
OPDVR &  & 17.2/33.3 & 13.9/23.3 & 12.2/16.7 & 49.2/60.0 & 8.6/\textbf{13.3} & 75.9/84.6 & 48.9/59.5 & 32.3/41.5 \\
\rowcolor{ssaBlue}
SSA (ours) &  & 22.2/\textbf{36.7} & 15.0/20.0 & \textbf{15.6}/\textbf{23.3} & 58.3/75.0 & 8.9/\textbf{13.3} & \textbf{79.1}/87.6 & 52.1/\textbf{63.7} & \textbf{35.9}/\textbf{45.7} \\
\midrule
\rowcolor{teacherGray}
Teacher & \multirow{5}{*}{8B-RL} & 31.4/53.3 & 24.4/26.7 & 19.7/30.0 & 75.0/87.5 & 11.9/16.7 & 87.4/93.4 & 64.1/73.1 & 44.8/54.4 \\
Vanilla OPD &  & 14.1/16.7 & 9.3/16.7 & \textbf{15.7}/10.0 & 47.7/57.5 & 6.3/10.0 & 72.3/81.8 & 45.5/54.4 & 30.1/35.3 \\
ExOPD &  & \textbf{19.8}/\textbf{33.3} & 11.7/13.3 & 10.9/13.3 & \textbf{56.8}/70.0 & 5.3/10.0 & 76.3/86.8 & 50.3/\textbf{61.1} & 33.0/41.1 \\
Uni-OPD &  & 15.4/30.0 & 14.3/16.7 & 11.5/\textbf{20.0} & 50.3/70.0 & 7.3/10.0 & 75.9/84.6 & 47.3/59.5 & 31.7/41.5 \\
OPDVR &  & 17.5/26.7 & 13.1/16.7 & 10.8/16.7 & 48.5/62.5 & 6.1/10.0 & 75.7/86.0 & 48.0/59.3 & 31.4/39.7 \\
\rowcolor{ssaBlue}
SSA (ours) &  & 19.4/\textbf{33.3} & \textbf{15.6}/\textbf{23.3} & 12.2/16.7 & 55.6/\textbf{72.5} & \textbf{9.2}/\textbf{13.3} & \textbf{77.9}/\textbf{87.8} & \textbf{50.6}/60.7 & \textbf{34.4}/\textbf{44.0} \\
\midrule
\rowcolor{teacherGray}
Teacher & \multirow{5}{*}{32B-RL} & 29.2/43.3 & 20.0/26.7 & 15.8/16.7 & 68.1/85.0 & 8.9/16.7 & 85.2/93.0 & 63.2/72.7 & 41.5/50.6 \\
Vanilla OPD &  & \textbf{15.0}/26.7 & 10.8/16.7 & \textbf{10.6}/13.3 & \textbf{51.0}/\textbf{70.0} & 5.3/6.7 & 74.1/85.6 & 45.4/56.8 & 30.3/39.4 \\
ExOPD &  & \textbf{17.8}/26.7 & 13.3/\textbf{23.3} & 10.0/\textbf{16.7} & \textbf{52.1}/62.5 & 5.3/6.7 & 74.1/82.2 & 46.6/57.6 & \textbf{31.3}/39.4 \\
Uni-OPD &  & 12.2/20.0 & 10.8/20.0 & 7.8/13.3 & 46.0/57.5 & 3.1/6.7 & 71.3/81.6 & 42.9/52.9 & 27.7/36.0 \\
OPDVR &  & 15.0/\textbf{30.0} & 9.7/13.3 & 9.7/10.0 & 49.2/57.5 & 5.0/6.7 & 74.0/84.0 & 46.0/57.4 & 29.8/37.0 \\
\rowcolor{ssaBlue}
SSA (ours) &  & 13.8/26.7 & \textbf{13.8}/\textbf{23.3} & 10.4/\textbf{16.7} & 50.2/62.5 & \textbf{7.1}/\textbf{13.3} & \textbf{76.4}/\textbf{87.0} & \textbf{47.3}/\textbf{60.0} & \textbf{31.3}/\textbf{41.4} \\
\bottomrule
\end{tabular}
\end{table*}

\begin{table*}[t!]
\centering
\small
\caption{Results trained on \textbf{DeepMath}, Setting 2: Teacher fixed as \textbf{Qwen3-8B-RL}, scaling the student. Each cell reports \textbf{avg@12 / modal@12}. \textbf{Bold} indicates the best result per column within each student block.}
\label{tab:dmath_s2}
\begin{tabular}{l|c|cccccccc}
\toprule
\textbf{Method} & \textbf{Student} & \textbf{AIME24} & \textbf{AIME25} & \textbf{AIME26} & \textbf{AMC23} & \textbf{HMMT25} & \textbf{MATH500} & \textbf{Olympiad} & \textbf{Avg.} \\
\midrule

\rowcolor{teacherGray}
Teacher & --- & 31.4/53.3 & 24.4/26.7 & 19.7/30.0 & 75.0/87.5 & 11.9/16.7 & 87.4/93.4 & 64.1/73.1 & 44.8/54.4 \\
\midrule
Student & \multirow{6}{*}{4B} & 19.8/36.7 & 17.3/23.3 & 16.4/23.3 & 60.1/67.5 & 10.3/13.3 & 80.5/87.6 & 54.4/63.8 & 37.0/45.1 \\
Vanilla OPD &  & 29.2/36.7 & 18.3/20.0 & 21.7/33.3 & 70.8/82.5 & 12.5/16.7 & 85.4/91.8 & 59.6/68.4 & 42.5/49.9 \\
ExOPD &  & 30.8/46.7 & \textbf{25.8}/36.7 & 19.2/30.0 & 71.7/85.0 & \textbf{14.2}/16.7 & 85.4/92.0 & 60.3/69.6 & 43.9/53.8 \\
Uni-OPD &  & 22.5/30.0 & 20.8/30.0 & 15.8/16.7 & 66.7/75.0 & 11.4/16.7 & 83.9/91.0 & 57.2/67.2 & 39.8/46.7 \\
OPDVR &  & 28.1/40.0 & 20.0/26.7 & 17.5/30.0 & 70.4/82.5 & 11.7/13.3 & 85.1/91.6 & 60.0/69.0 & 41.8/50.4 \\
\rowcolor{ssaBlue}
SSA (ours) &  & \textbf{45.8}/\textbf{63.3} & \textbf{36.4}/\textbf{53.3} & \textbf{39.2}/\textbf{56.7} & \textbf{85.0}/\textbf{95.0} & \textbf{27.2}/\textbf{33.3} & \textbf{90.9}/\textbf{95.4} & \textbf{71.3}/\textbf{79.0} & \textbf{56.5}/\textbf{68.0} \\
\midrule
Student & \multirow{6}{*}{8B} & 28.1/40.0 & 18.9/26.7 & 16.1/16.7 & 68.8/82.5 & 8.9/13.3 & 84.1/89.8 & 58.9/66.8 & 40.5/48.0 \\
Vanilla OPD &  & 33.3/43.3 & 21.9/26.7 & 23.3/26.7 & 74.4/85.0 & 11.1/13.3 & 87.1/93.4 & 63.5/72.3 & 44.9/51.5 \\
ExOPD &  & 33.6/46.7 & 23.3/26.7 & 20.6/23.3 & 74.6/87.5 & 12.8/13.3 & 87.0/92.6 & 64.6/71.9 & 45.2/51.7 \\
Uni-OPD &  & 29.7/46.7 & 21.4/30.0 & 19.2/23.3 & 74.0/92.5 & 12.2/13.3 & 86.1/91.0 & 62.1/71.1 & 43.5/52.6 \\
OPDVR &  & 33.1/50.0 & 22.2/33.3 & 21.4/33.3 & 73.5/85.0 & 12.2/16.7 & 86.9/92.8 & 63.7/73.7 & 44.7/55.0 \\
\rowcolor{ssaBlue}
SSA (ours) &  & \textbf{66.7}/\textbf{83.3} & \textbf{58.1}/\textbf{73.3} & \textbf{58.9}/\textbf{63.3} & \textbf{94.0}/\textbf{97.5} & \textbf{36.1}/\textbf{46.7} & \textbf{95.7}/\textbf{97.2} & \textbf{81.9}/\textbf{84.9} & \textbf{70.2}/\textbf{78.0} \\
\bottomrule
\end{tabular}
\end{table*}

\section{Results on DeepMath}
\label{deepmathresults}

To verify that SSA is not specific to a single training dataset, we repeat all experiments on DeepMath. Tables~\ref{tab:dmath_s1} and~\ref{tab:dmath_s2} report the full results under the same two settings as the main experiments. The trends on DeepMath closely mirror those observed on DAPO-Math-17K. SSA consistently achieves the best average performance across nearly all teacher-student configurations, confirming that the advantage of SSA generalizes across training data. In the cross-architecture setting, SSA obtains improvements over the baselines. In the same-architecture setting, the improvement is substantially larger, replicating the pattern seen on DAPO-Math-17K.

\section{Degradation and Acquisition on DeepMath}
\label{deepmathresults2}

\begin{figure*}[t!]
\centering
    \begin{subfigure}[b]{0.24\textwidth}
        \centering
        \includegraphics[width=\columnwidth]{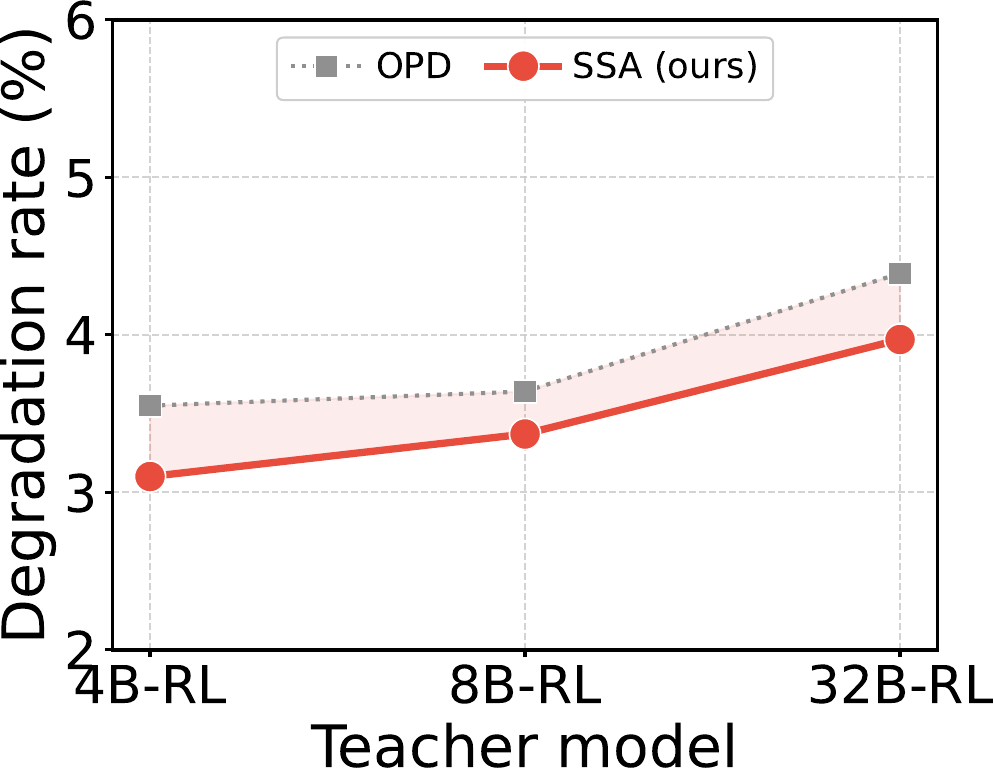}
        \caption{Avg@12.}
        \label{fig:dmath_degradation_a}
    \end{subfigure}
    \hfill
    \begin{subfigure}[b]{0.24\textwidth}
        \centering
        \includegraphics[width=\columnwidth]{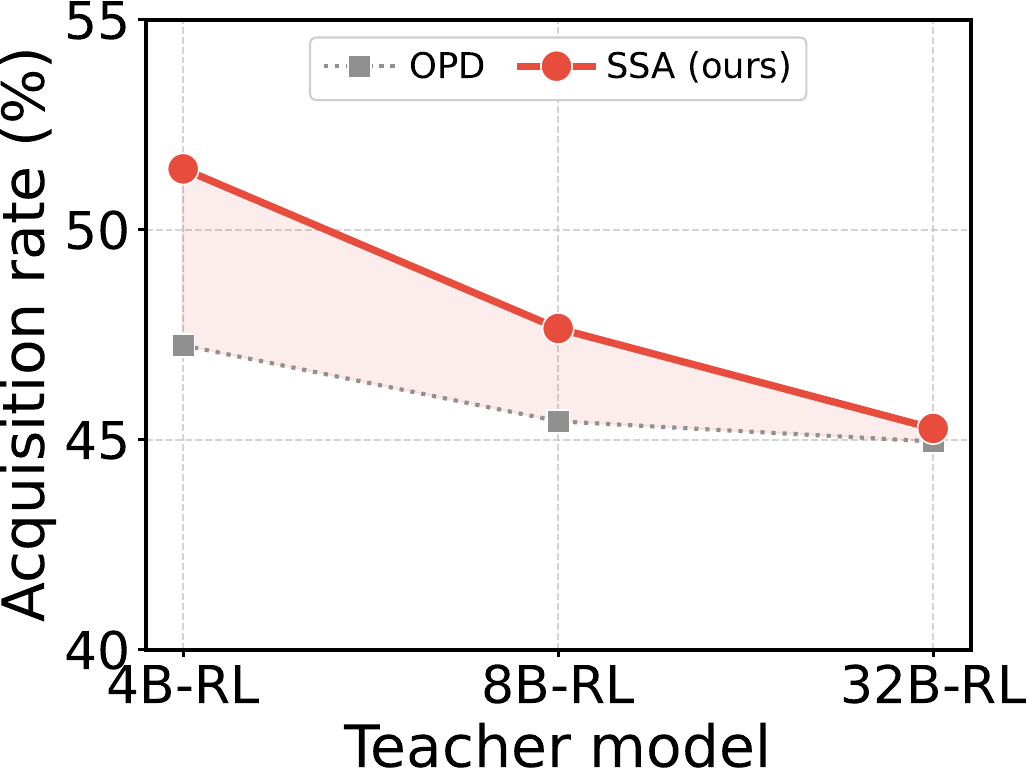}
        \caption{Avg@12.}
        \label{fig:dmath_degradation_c}
    \end{subfigure}
    \hfill
    \begin{subfigure}[b]{0.24\textwidth}
        \centering
        \includegraphics[width=\columnwidth]{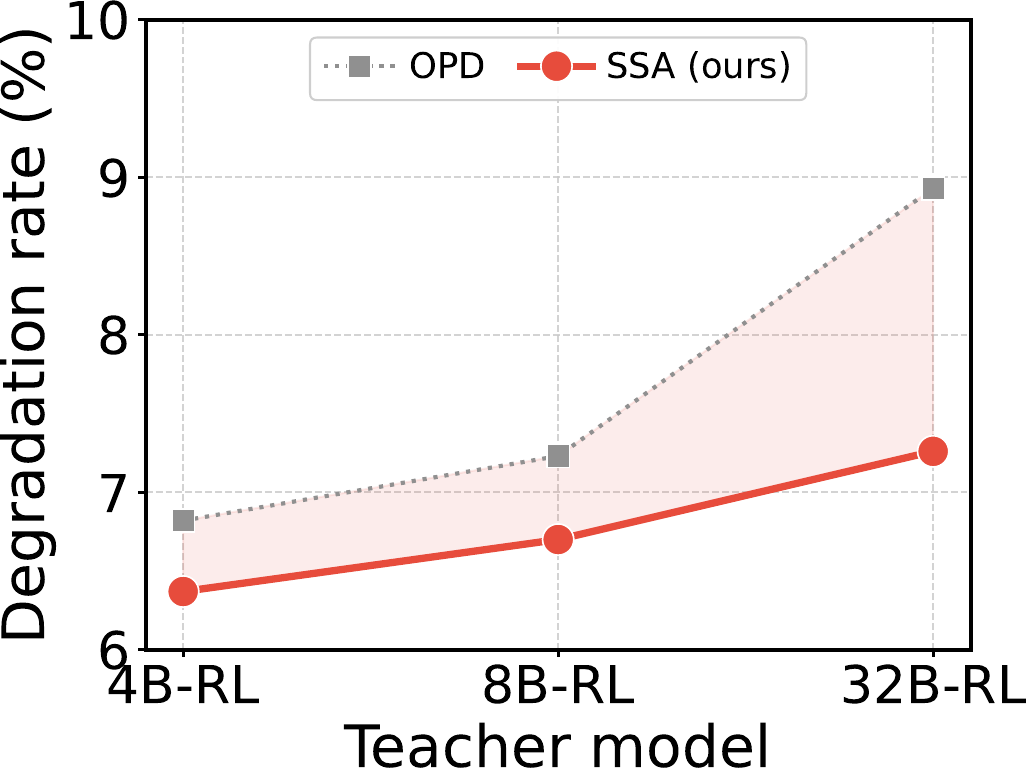}
        \caption{Modal@12.}
        \label{fig:dmath_degradation_b}
    \end{subfigure}
    \hfill
    \begin{subfigure}[b]{0.24\textwidth}
        \centering
        \includegraphics[width=\columnwidth]{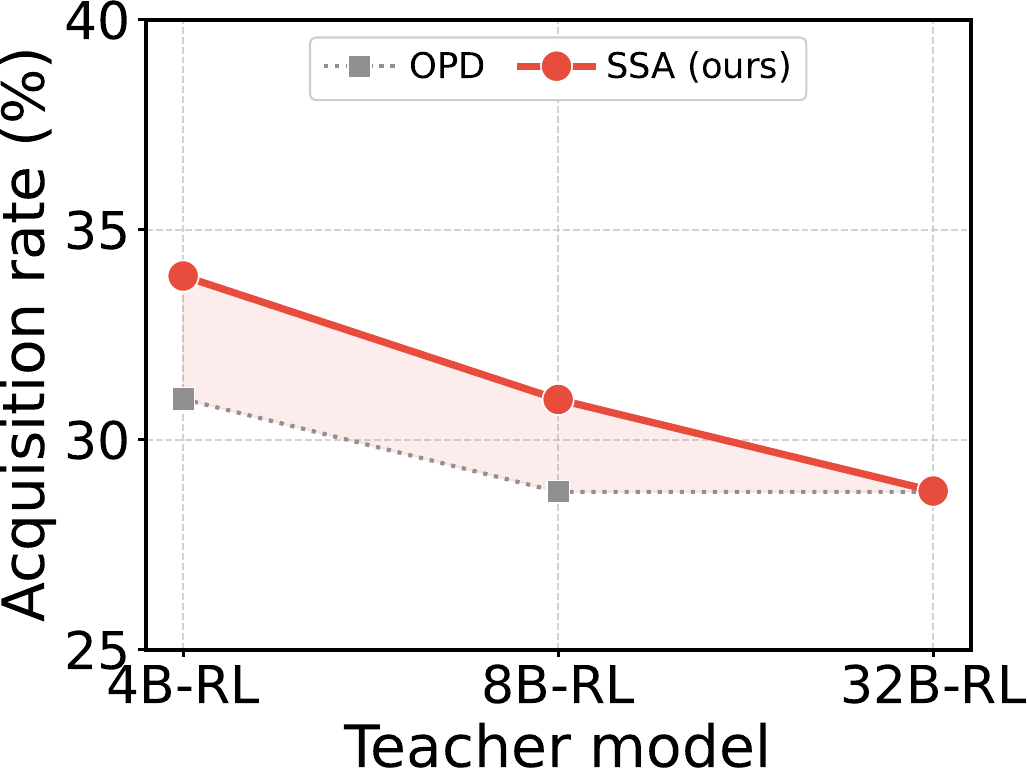}
        \caption{Modal@12.}
        \label{fig:dmath_degradation_d}
    \end{subfigure}
\caption{Degradation rate ($\downarrow$) and acquisition rate ($\uparrow$) under two metrics with fixed 1.7B student across teacher sizes.}

\label{fig:dmath_degradation}
\end{figure*}

We report the degradation and acquisition rates on DeepMath under both evaluation metrics, as shown in Figure~\ref{fig:dmath_degradation}. We mainly evaluate on vanilla OPD and SSA,  and the findings is similar with those on DAPO-Math-17K: SSA outperforms vanilla OPD in both reducing the degradation rate and improving the acquisition rate, confirming that SSA preserves existing competence and facilitates new knowledge acquisition across training datasets. Similarly, when the teacher substantially exceeds the student in scale (e.g., a 32B teacher distilling to a 1.7B student), the degradation rate is markedly higher and the acquisition rate lower compared with more moderate gaps, indicating that an excessive teacher-student gap inherently limits distillation effectiveness: the teacher's distribution is too distant for the student to absorb productively, making it more susceptible to overwriting established reasoning patterns while struggling to acquire new capabilities.

\section{Same-Architecture Distillation Analysis}
\label{app:same_arch}

\begin{figure}[t!]
\centering
\begin{minipage}[t]{0.65\columnwidth}
\vspace{0pt}
\centering
\scriptsize
\captionof{table}{Same-architecture distillation results on math reasoning benchmarks. \textbf{Bold} indicates the best result per block.}
\label{tab:appendix_same_arch}
\begin{tabular}{l|l|cc|cc}
\toprule
 & & \multicolumn{2}{c|}{\textbf{DAPO-Math-17K}} & \multicolumn{2}{c}{\textbf{DeepMath}} \\
\textbf{Method} & \textbf{Setting} & \textbf{Avg@12} & \textbf{Modal@12} & \textbf{Avg@12} & \textbf{Modal@12} \\
\midrule
Student & \multirow{6}{*}{\shortstack{8B-RL\\$\downarrow$\\8B}} & 40.5 & 48.0 & 40.5 & 48.0 \\
Vanilla OPD &  & 42.6 & 50.6 & 44.9 & 51.5 \\
ExOPD &  & 43.0 & 51.6 & 45.2 & 51.7 \\
Uni-OPD &  & 42.5 & 50.4 & 43.5 & 52.6 \\
OPDVR &  & 42.9 & 51.8 & 44.7 & 55.0 \\
\rowcolor{ssaBlue}
SSA (ours) &  & \textbf{58.4} & \textbf{65.7} & \textbf{70.2} & \textbf{78.0} \\
\midrule
Student & \multirow{6}{*}{\shortstack{4B-RL\\$\downarrow$\\4B}} & 37.0 & 45.1 & 37.0 & 45.1 \\
Vanilla OPD &  & 39.3 & 46.2 & 41.5 & 48.4 \\
ExOPD &  & 42.0 & 47.1 & 44.6 & 53.7 \\
Uni-OPD &  & 42.5 & 48.2 & 43.1 & 51.2 \\
OPDVR &  & 41.3 & 50.0 & 42.4 & 51.1 \\
\rowcolor{ssaBlue}
SSA (ours) &  & \textbf{53.1} & \textbf{60.3} & \textbf{65.2} & \textbf{71.9} \\
\bottomrule
\end{tabular}
\end{minipage}%
\hfill
\begin{minipage}[t]{0.32\columnwidth}
\vspace{0pt}
\centering
\includegraphics[width=\linewidth]{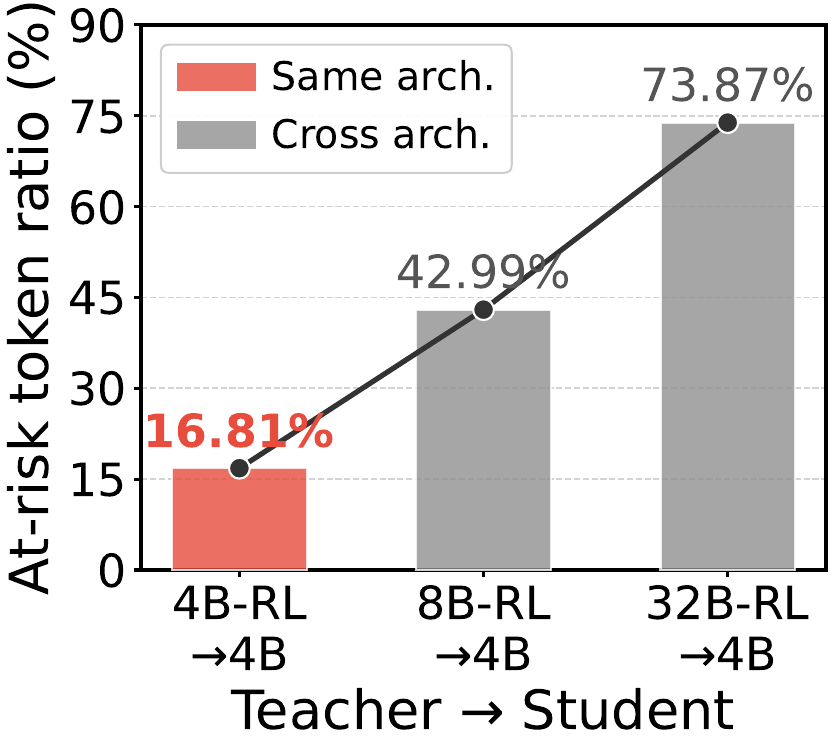}
\caption{At-risk token ratio across same-architecture and cross-architecture OPD.}
\label{fig:at_risk}
\end{minipage}
\end{figure}

Table~\ref{tab:appendix_same_arch} presents same-architecture distillation results under two settings (8B-RL$\to$8B and 4B-RL$\to$4B) on both DAPO-Math-17K and DeepMath, reporting the 7-benchmark average under avg@12 and modal@12. SSA substantially outperforms all baselines in both same-architecture configurations and surpasses the teacher. Notably, this improvement is unique to SSA, whereas all existing baselines saturate near the teacher's performance.

To investigate why same-architecture distillation benefits more from SSA, we first analyze the at-risk token ratio (the proportion of tokens on student-correct trajectories where the teacher assigns lower probability than the student) across one same-architecture setting (4B-RL$\to$4B) and two cross-architecture settings (8B-RL$\to$4B and 32B-RL$\to$4B), as shown in Figure~\ref{fig:at_risk}. The same-architecture setting exhibits a substantially lower at-risk token ratio than both cross-architecture settings, and the ratio increases as the teacher-student size gap widens. Because the student and teacher share an identical representation space, routine reasoning steps are already closely aligned. Consequently, conflicts concentrate on divergences in reasoning depth, particularly when the student attempts longer derivations or verification steps beyond the concise teacher's preferred stopping point.

\begin{figure*}[t]
\centering
\includegraphics[width=0.98\textwidth]{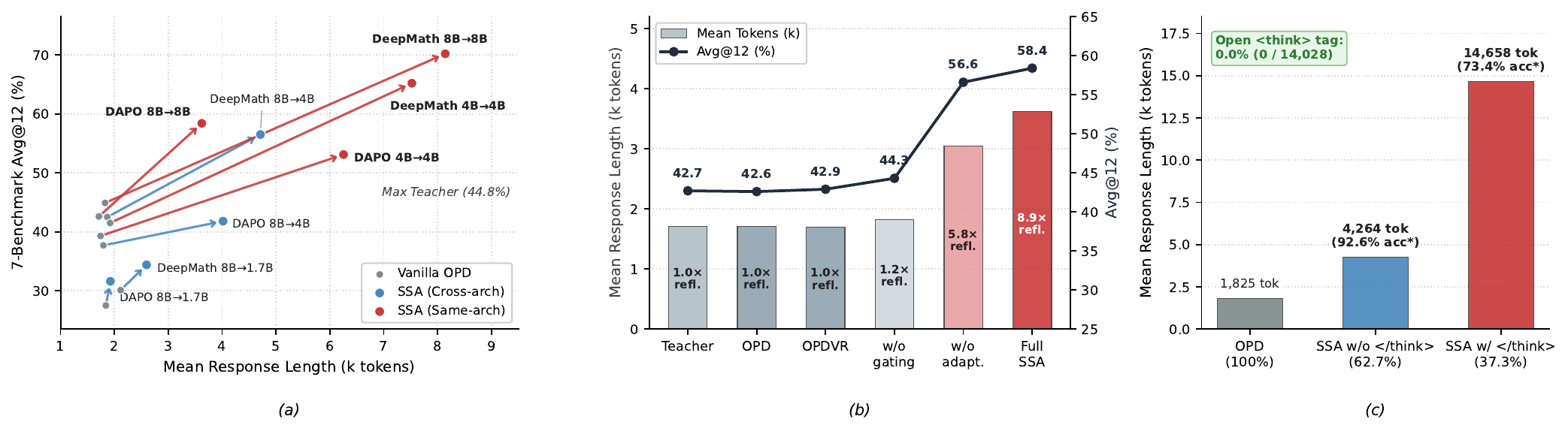}
\caption{Analysis of same-architecture. (a) Response length versus 7-benchmark avg@12 from Vanilla OPD to SSA across cross- and same-architecture settings. (b) Ablation on DAPO 8B-RL$\to$8B comparing mean response length, self-verification cue frequency (annotated inside bars), and avg@12. (c)~Breakdown of \texttt{</think>} occurrences on DeepMath 8B-RL$\to$8B, where $^*$denotes sample-level micro-averaged accuracy across all evaluation responses.}
\label{fig:overshoot}
\end{figure*}

Figure~\ref{fig:overshoot} further validates this mechanism from three perspectives. First, comparing response length and accuracy across settings (Figure~\ref{fig:overshoot}a) reveals two distinct regimes: small cross-architecture students improve accuracy with nearly unchanged response lengths through pure degradation protection, whereas same-architecture and high-capacity students break out of the teacher's brevity regime to achieve larger gains. Second, ablation results (Figure~\ref{fig:overshoot}b) confirm that this expansion is causally driven by SSA: removing trajectory gating collapses response length, self-verification frequency, and accuracy back to the teacher and OPD level. Third, auditing the generated outputs shows that longer responses reflect substantially more self-verification and backtracking rather than degenerate repetition or template leakage, as opening \texttt{<think>} tags are completely absent across all models under the shared non-thinking template. Under stronger training pressure, SSA additionally develops a spontaneous multi-pass behavior on harder problems, emitting a solitary closing \texttt{</think>} token after an initial solution to initiate a second derivation pass (Figure~\ref{fig:overshoot}c), while responses without this token already exhibit expanded reasoning and higher accuracy.

\section{Impact of Teacher Quality}
\label{app:teacher_quality}

We investigate the role of teacher quality by replacing the RL-reinforced teacher with its original counterpart and comparing SSA distillation performance under both configurations. Table~\ref{tab:teacher_compare} reports the 7-benchmark average results across five settings on both DAPO-Math-17K and DeepMath. The RL-reinforced teacher almost consistently outperforms the original teacher, confirming that effective distillation requires a sufficiently capable teacher.

However, scaling up the teacher does not always translate to better distillation. With the student fixed at 1.7B, increasing the teacher size whether RL-reinforced or original eventually leads to diminished distillation performance, as larger teachers introduce a wider capability gap that hinders productive learning. These findings reveal a trade-off in teacher selection: the teacher must be strong enough to provide informative guidance, yet not so distant from the student that the distillation signal becomes counterproductive. 

\begin{table*}[t]
\centering
\small
\caption{SSA with RL-teacher vs.\ Original-teacher on DAPO-Math-17K (top) and DeepMath (bottom). Each cell reports \textbf{avg@12 / modal@12}. \textbf{Bold} indicates the better result per benchmark within each setting.}
\label{tab:teacher_compare}
\begin{tabular}{l|l|cccccccc}
\toprule
\textbf{Setting} & \textbf{Teacher} & \textbf{AIME24} & \textbf{AIME25} & \textbf{AIME26} & \textbf{AMC23} & \textbf{HMMT25} & \textbf{MATH500} & \textbf{Olympiad} & \textbf{Avg.} \\
\midrule
\multicolumn{10}{l}{\textit{DAPO-Math-17K}} \\
\midrule
\multirow{2}{*}{4B$\to$1.7B} & RL & \textbf{19.7}/\textbf{40.0} & \textbf{16.4}/\textbf{20.0} & \textbf{14.4}/\textbf{16.7} & \textbf{49.6}/60.0 & \textbf{7.2}/\textbf{10.0} & \textbf{75.8}/\textbf{83.4} & \textbf{48.9}/\textbf{61.1} & \textbf{33.1}/\textbf{41.6} \\
 & Original & 16.9/26.7 & 13.6/\textbf{20.0} & 10.3/13.3 & 48.5/\textbf{62.5} & 6.4/\textbf{10.0} & 74.6/82.4 & 46.6/57.8 & 31.0/39.0 \\
\midrule
\multirow{2}{*}{8B$\to$1.7B} & RL & 15.8/\textbf{30.0} & \textbf{13.3}/\textbf{20.0} & \textbf{12.8}/\textbf{16.7} & 48.3/60.0 & \textbf{6.9}/\textbf{10.0} & \textbf{75.6}/\textbf{84.6} & \textbf{48.3}/\textbf{59.3} & \textbf{31.6}/\textbf{40.1} \\
 & Original & \textbf{16.7}/23.3 & 11.7/\textbf{20.0} & 10.6/13.3 & \textbf{50.4}/\textbf{62.5} & 6.7/\textbf{10.0} & 73.7/82.8 & 46.6/57.0 & 30.9/38.4 \\
\midrule
\multirow{2}{*}{32B$\to$1.7B} & RL & 15.0/23.3 & \textbf{12.8}/\textbf{16.7} & \textbf{9.7}/\textbf{13.3} & \textbf{48.3}/\textbf{62.5} & \textbf{5.8}/\textbf{10.0} & \textbf{73.2}/81.8 & 44.3/56.4 & \textbf{29.9}/37.7 \\
 & Original & \textbf{17.2}/\textbf{26.7} & 8.3/\textbf{16.7} & 9.4/\textbf{13.3} & 46.9/\textbf{62.5} & 3.9/\textbf{10.0} & 73.1/\textbf{83.8} & \textbf{44.5}/\textbf{56.6} & 29.1/\textbf{38.5} \\
\midrule
\multirow{2}{*}{8B$\to$4B} & RL & \textbf{25.6}/\textbf{40.0} & \textbf{20.3}/\textbf{30.0} & \textbf{19.4}/\textbf{26.7} & \textbf{71.0}/\textbf{87.5} & \textbf{13.3}/\textbf{20.0} & \textbf{84.9}/\textbf{91.8} & \textbf{58.4}/\textbf{68.2} & \textbf{41.8}/\textbf{52.0} \\
 & Original & 20.0/26.7 & 16.1/20.0 & 13.6/16.7 & 63.5/75.0 & 8.9/13.3 & 81.6/88.4 & 53.7/63.1 & 36.8/43.3 \\
\midrule
\multirow{2}{*}{8B$\to$8B} & RL & \textbf{52.8}/\textbf{63.3} & \textbf{37.5}/\textbf{46.7} & \textbf{40.0}/\textbf{50.0} & \textbf{87.9}/\textbf{95.0} & \textbf{24.7}/\textbf{30.0} & \textbf{92.3}/\textbf{95.6} & \textbf{73.3}/\textbf{79.4} & \textbf{58.4}/\textbf{65.7} \\
 & Original & 25.8/40.0 & 20.8/30.0 & 15.6/16.7 & 66.3/77.5 & 9.7/13.3 & 84.1/90.8 & 58.7/67.0 & 40.1/47.9 \\
\midrule
\midrule
\multicolumn{10}{l}{\textit{DeepMath}} \\
\midrule
\multirow{2}{*}{4B$\to$1.7B} & RL & \textbf{22.2}/\textbf{36.7} & \textbf{15.0}/\textbf{20.0} & \textbf{15.6}/\textbf{23.3} & \textbf{58.3}/\textbf{75.0} & \textbf{8.9}/\textbf{13.3} & \textbf{79.1}/\textbf{87.6} & \textbf{52.1}/\textbf{63.7} & \textbf{35.9}/\textbf{45.7} \\
 & Original & 15.3/23.3 & 11.7/16.7 & 10.6/16.7 & 49.2/65.0 & 6.1/6.7 & 75.4/82.4 & 47.9/57.2 & 30.9/38.3 \\
\midrule
\multirow{2}{*}{8B$\to$1.7B} & RL & \textbf{19.4}/\textbf{33.3} & \textbf{15.6}/\textbf{23.3} & \textbf{12.2}/\textbf{16.7} & \textbf{55.6}/\textbf{72.5} & \textbf{9.2}/\textbf{13.3} & \textbf{77.9}/\textbf{87.8} & \textbf{50.6}/\textbf{60.7} & \textbf{34.4}/\textbf{44.0} \\
 & Original & 15.6/23.3 & 11.7/\textbf{23.3} & 10.8/16.7 & 52.5/67.5 & 6.4/\textbf{13.3} & 75.0/84.6 & 48.0/59.1 & 31.4/41.1 \\
\midrule
\multirow{2}{*}{32B$\to$1.7B} & RL & 13.8/\textbf{26.7} & \textbf{13.8}/\textbf{23.3} & \textbf{10.4}/\textbf{16.7} & \textbf{50.2}/\textbf{62.5} & \textbf{7.1}/\textbf{13.3} & \textbf{76.4}/\textbf{87.0} & \textbf{47.3}/\textbf{60.0} & \textbf{31.3}/\textbf{41.4} \\
 & Original & \textbf{11.7}/26.7 & 11.9/20.0 & 10.0/13.3 & 45.4/57.5 & 4.7/6.7 & 73.2/82.8 & 45.2/55.4 & 28.9/37.5 \\
\midrule
\multirow{2}{*}{8B$\to$4B} & RL & \textbf{45.8}/\textbf{63.3} & \textbf{36.4}/\textbf{53.3} & \textbf{39.2}/\textbf{56.7} & \textbf{85.0}/\textbf{95.0} & \textbf{27.2}/\textbf{33.3} & \textbf{90.9}/\textbf{95.4} & \textbf{71.3}/\textbf{79.0} & \textbf{56.5}/\textbf{68.0} \\
 & Original & 20.6/30.0 & 16.4/26.7 & 14.7/23.3 & 64.8/77.5 & 9.2/13.3 & 81.9/89.8 & 54.6/65.0 & 37.5/46.5 \\
\midrule
\multirow{2}{*}{8B$\to$8B} & RL & \textbf{66.7}/\textbf{83.3} & \textbf{58.1}/\textbf{73.3} & \textbf{58.9}/\textbf{63.3} & \textbf{94.0}/\textbf{97.5} & \textbf{36.1}/\textbf{46.7} & \textbf{95.7}/\textbf{97.2} & \textbf{81.9}/\textbf{84.9} & \textbf{70.2}/\textbf{78.0} \\
 & Original & 26.4/36.7 & 20.3/26.7 & 19.2/33.3 & 69.0/77.5 & 11.1/16.7 & 83.6/90.0 & 59.4/68.2 & 41.3/49.9 \\
\bottomrule
\end{tabular}
\end{table*}

\section{Additional Case Studies}
\label{case}

We provide two types of case studies in the supplementary material. First, we visualize token-level teacher-student conflicts on correctly solved trajectories, illustrating where the teacher suppresses tokens the student already handles well. Second, we present cases where the student originally solves the problem correctly but OPD introduces errors at critical reasoning steps, leading to incorrect final answers. SSA preserves the student's original reasoning at these key steps and arrives at the correct solution.

\begin{figure*}[hbpt]
\centering
\includegraphics[width=0.95\textwidth]{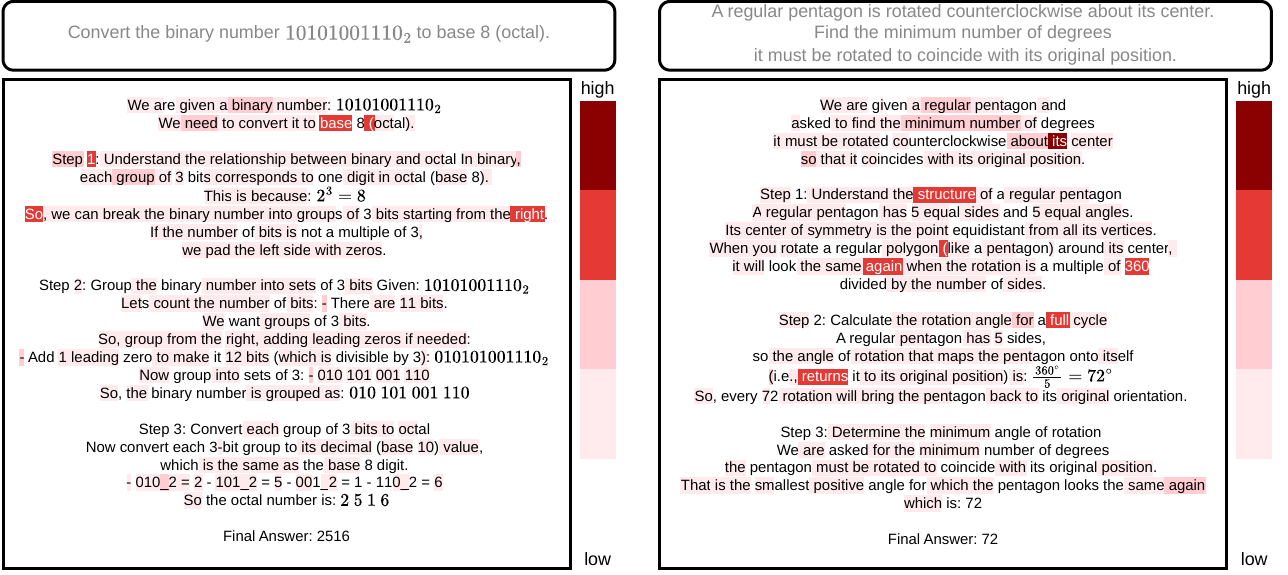}
\caption{Conflict case study.}
\label{fig:conflictcaseappendix}
\vspace{-2ex}
\end{figure*}

\begin{figure*}[hbpt]
\centering
\begin{minipage}[t]{0.48\textwidth}
\centering
\includegraphics[width=\textwidth]{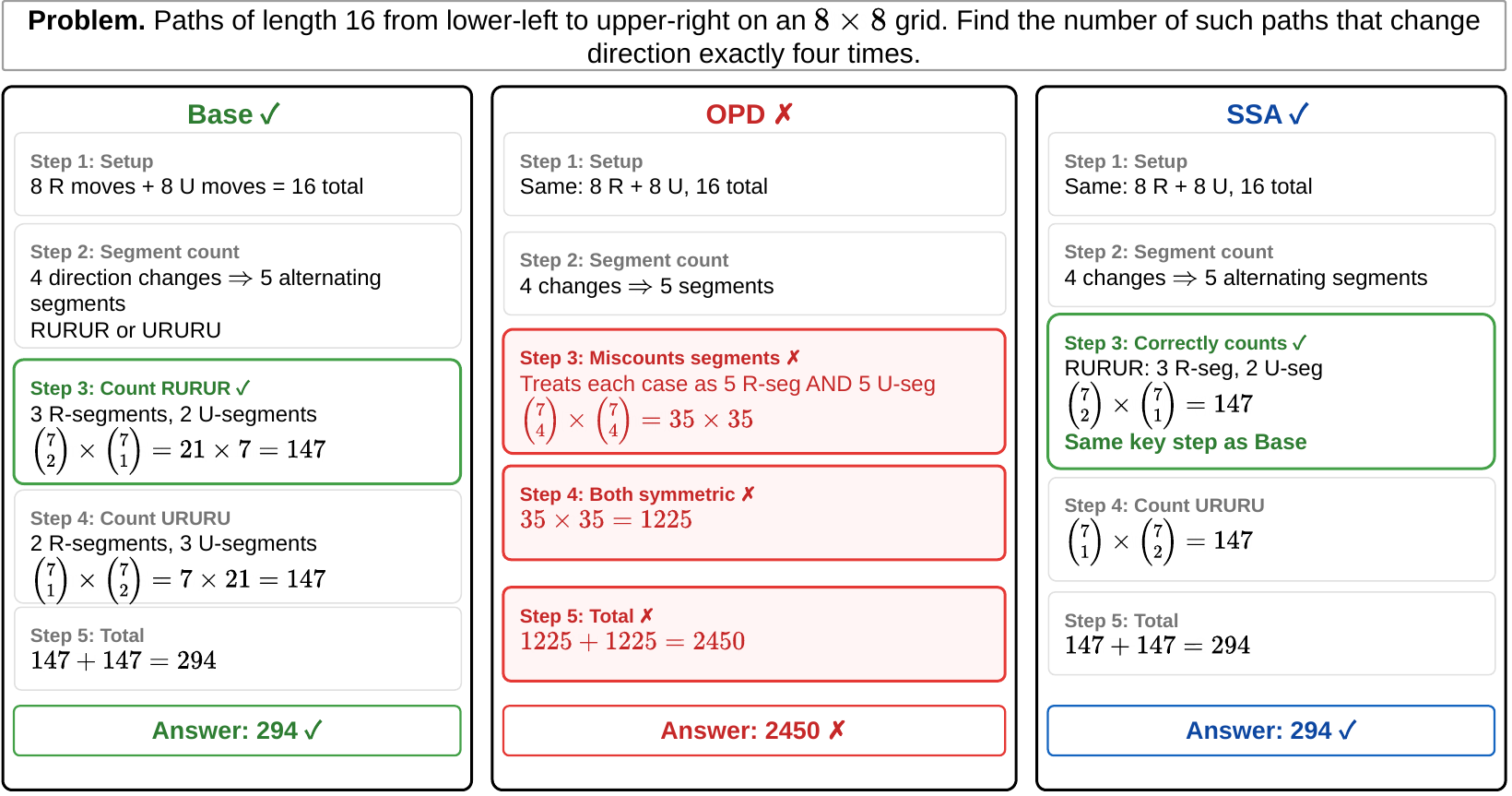}
\end{minipage}
\hfill
\begin{minipage}[t]{0.48\textwidth}
\centering
\includegraphics[width=\textwidth]{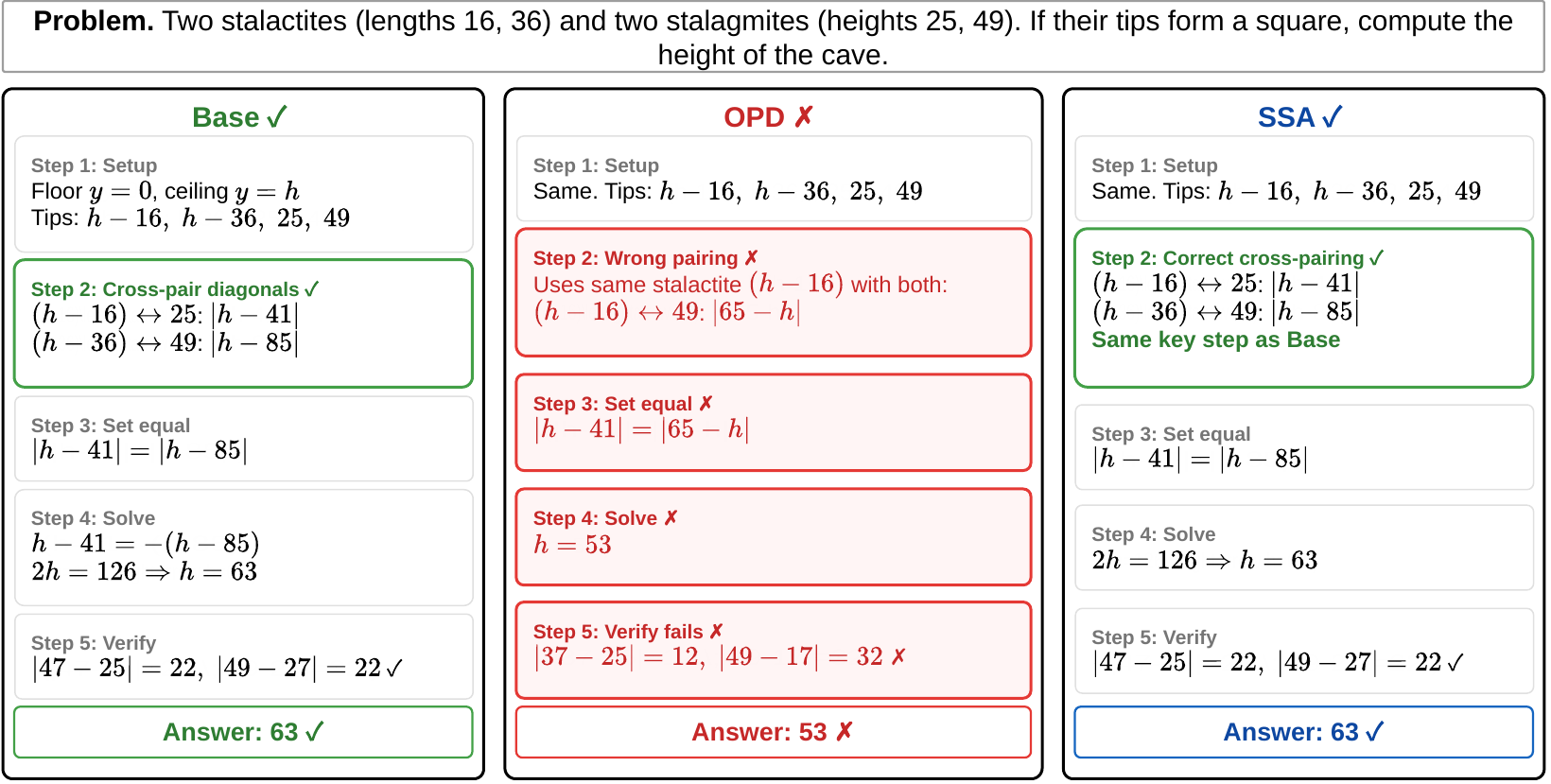}
\end{minipage}
\caption{Case study. OPD causes the student to diverge from a correct reasoning path at a critical step, while SSA preserves the key step and reaches the correct answer.}
\label{fig:case_study2}
\vspace{-2ex}
\end{figure*}

\section{Limitations}

We identify two primary limitations of our work. First, SSA relies on a verifiable outcome reward $R$ to gate trajectory-level activation, ensuring that anchoring is applied only to reliably correct rollouts. While this design naturally applies to verifiable reasoning domains such as mathematics and code generation, it cannot be directly transferred to open-ended tasks lacking deterministic verifiers (e.g., creative writing or general dialogue). Extending SSA to such domains would require substituting rule-based verifiers with learned reward models or LLM-as-a-judge signals, which we leave for future work. Second, our empirical evaluation focuses on multiple model scales within the Qwen3-Instruct family under standard (non-thinking) generation settings. Although this provides a controlled testbed for isolating teacher-student capability gaps, validating SSA across diverse model families and extended long-horizon thinking modes remains an important direction for further investigation.

%%%%%%%%%%%%%%%%%%%%%%%%%%%%%%%%%%%%%%%%%%%%%%%%%%%%%%%%%%%%%%%%%%%%%%%%%%%%%%%
%%%%%%%%%%%%%%%%%%%%%%%%%%%%%%%%%%%%%%%%%%%%%%%%%%%%%%%%%%%%%%%%%%%%%%%%%%%%%%%

\end{document}